\documentclass[11pt,letterpaper]{article}
\usepackage[margin=1in]{geometry}
\usepackage[T1]{fontenc}
\usepackage{iftex}
\ifPDFTeX
  \usepackage[utf8]{inputenc}
\fi
\usepackage{newtxtext,newtxmath}
\usepackage{microtype}
\usepackage{amsmath}
\usepackage{graphicx}
\usepackage{float}
\usepackage{booktabs,tabularx,array}
\usepackage[font=small,labelfont=bf,labelsep=period]{caption}
\usepackage{placeins}
\usepackage{needspace}
\usepackage{xurl}
\usepackage[hidelinks,unicode]{hyperref}
\usepackage{bookmark}
\newcommand{\extendedresults}[1]{\href{https://github.com/OVRLab/Granite-Jev---Improving-Small-Language-Models-with-Selective-Verification/blob/main/supplement/extended_results.pdf}{#1 in the extended results}}
\hypersetup{
  pdftitle={Selective Answer Replacement in Frozen Language Models},
  pdfauthor={Jubba Smail and Massa Baali},
  pdfsubject={An empirical study of conservative two-candidate replacement},
  pdfkeywords={language models, answer selection, verification, sampling, reliability}
}
\title{Selective Answer Replacement\\in Frozen Language Models}
\author{%
\begin{tabular}[t]{@{}l@{}}
\normalsize\textbf{Jubba Smail}\\
\small Open Virtual Research Lab, Netherlands\\
\small \href{mailto:jubba@ovrlab.io}{\texttt{jubba@ovrlab.io}}
\end{tabular}
\hspace{2em}
\begin{tabular}[t]{@{}l@{}}
\normalsize\textbf{Massa Baali}\\
\small Carnegie Mellon University, USA\\
\small \href{mailto:mbaali@cs.cmu.edu}{\texttt{mbaali@cs.cmu.edu}}
\end{tabular}}
\date{December 2026}

\newcommand{\SamplingUnknownGeneration}{2}
\newcommand{\SamplingUnknownJev}{0}

\newcommand{\ConfirmArcOneGain}{5.02}

\newcommand{\ConfirmCsqaOneJev}{52.99}

\newcommand{\ConfirmCsqaOneVote}{62.90}
\newcommand{\ConfirmCsqaOneOracle}{60.11}

\newcommand{\ConfirmCsqaThreeGain}{2.05}

\newcommand{\ConfirmCallRate}{97.55}

\newcommand{\ConfirmReplaceRate}{13.85}

\newcommand{\FactualValidationHits}{45}
\newcommand{\FactualValidationCount}{60}
\newcommand{\FactualValidationAgreement}{75.0}
\newcommand{\FactualValidationLower}{62.8}
\newcommand{\FactualValidationUpper}{84.2}

\newcommand{\FactsCount}{856}
\newcommand{\FactsAnswers}{1,668}

\newcommand{\FactsGain}{6.43}
\newcommand{\FactsLower}{4.67}
\newcommand{\FactsUpper}{8.29}
\newcommand{\FactsSampleGain}{5.49}
\newcommand{\FactsSampleLower}{3.27}
\newcommand{\FactsSampleUpper}{7.83}
\newcommand{\FactsFixes}{60}
\newcommand{\FactsDamage}{5}

\newcommand{\FormatCsqaOneJev}{71.39}

\newcommand{\MarginHigher}{5}
\newcommand{\MarginLower}{7}
\newcommand{\MarginTied}{1}

\newcommand{\ReplacementArcThreeNetCapture}{96.88}

\newcommand{\ReplacementCsqaOneNetCapture}{36.50}

\newcommand{\ParserCsqaGreedyRecovered}{735}
\newcommand{\ParserCsqaSelectedRecovered}{674}

\newcommand{\ParserCsqaCommonPairs}{2,084}

\newcommand{\ParserCsqaCommonGain}{2.74}

\newcommand{\CodeAttribCases}{1,140}
\newcommand{\CodeAttribNative}{126}
\newcommand{\CodeAttribSample}{128}
\newcommand{\CodeAttribSelected}{155}
\newcommand{\CodeAttribOpportunity}{56}
\newcommand{\CodeAttribFixes}{37}
\newcommand{\CodeAttribMissed}{19}
\newcommand{\CodeAttribDamage}{8}

\newcommand{\CodeAttribGain}{2.54}
\newcommand{\CodeAttribScore}{13.60}

\newcommand{\PrimaryCsqaLostFixes}{81}
\newcommand{\PrimaryCsqaAvoidedHarm}{65}

\newcommand{\DeployOneImprovements}{14}
\newcommand{\DeployOneRegressions}{2}
\newcommand{\DeployThreeImprovements}{7}
\newcommand{\DeployThreeRegressions}{1}
\newcommand{\GapCsqaStrictAuc}{0.820}

\newcommand{\GapCsqaTolerantAuc}{0.921}

\newcommand{\FamilyQwenArcGain}{1.43}

\newcommand{\FamilyQwenCsqaGain}{2.35}

\newcommand{\FamilyPhiArcGain}{2.93}

\newcommand{\FamilyPhiCsqaGain}{4.18}

\newcommand{\MathGraniteGain}{6.90}

\newcommand{\MathPhiGreedyJoint}{83.17}
\newcommand{\MathPhiFixedJoint}{83.55}
\newcommand{\MathPhiZeroJoint}{81.96}

\newcommand{\MathQwenGain}{1.74}

\newcommand{\MathSelectedFrequency}{38.52}

\newcommand{\OrderGraniteSwitches}{282}
\newcommand{\OrderGraniteGradeChanges}{37}
\newcommand{\OrderFamilySwitches}{34}
\newcommand{\OrderFamilyGradeChanges}{2}

\newcommand{\PairPhysical}{23,297}
\newcommand{\PairSkips}{445}

\newcommand{\PairGraniteGain}{1.26}

\newcommand{\PairPhiGain}{0.43}
\newcommand{\PairPhiJointGS}{83.85}
\newcommand{\PairPhiJointSS}{80.01}
\newcommand{\PairQwenGain}{0.91}

\newcommand{\OpenPairForwards}{46,594}

\newcommand{\OpenPairSkips}{445}

\newcommand{\method}{SAR--Jev}
\begin{document}
\maketitle
\begin{abstract}
Language models can produce plausible but incorrect responses even when another
generation from the same frozen model answers correctly. Recovering these
alternatives could improve reliability at inference time, but replacement can
also discard an answer that was already correct. We study this trade-off in
\emph{selective answer replacement} (SAR): a greedy response is paired with one independent sample,
which replaces it only when an external verifier assigns a sufficiently higher
score. Prospective ARC-Challenge and CommonsenseQA evaluations with Jev improve
strict final-choice accuracy by 2.05--5.02 percentage points across Granite 1B
and 3B, with significant gains in all four comparisons. A common prospective
GSM8K protocol yields numeric-answer gains of
\MathQwenGain{}--\MathGraniteGain{} percentage points across Granite, Phi and Qwen, significant on all
three models. Separating available corrections, recovered errors and harmful
replacements shows how a weaker standalone sample can still supply useful
answers. Jev, Clef and an OpenAI decision model also each improve on greedy
when scoring identical saved responses. Requiring a larger score advantage
before replacing an answer prevents some harmful changes but also misses useful
corrections. Choosing this requirement on separate development questions did
not establish a better balance of these errors than always choosing the
higher-scored answer, under the tested weighting of errors. Grading requirements
can change which policy is preferred.
On the measured deployment cohort, median warm serial latency is approximately three
times greedy latency; voting or a larger model offers a better observed
accuracy--latency trade-off in some comparisons.
In this two-candidate setting, gains over greedy do not by themselves establish
the value of a retention margin or a preferred deployment policy.

\end{abstract}

\section{Introduction}
A language model can give an incorrect yet plausible answer to a question it
answers correctly on another attempt. Sampling exposes this variation without
changing its parameters~\cite{selfconsistency,ref3}: an initial failure need
not mean a correct answer lies beyond the model's capability. But deciding
whether to use an alternative introduces a second risk. Replacement can recover
a missed success or destroy a correct initial answer, and aggregate accuracy
can conceal the latter. We ask: \emph{How much improvement can a frozen language
model obtain from one sampled alternative, and how many initially correct
answers are lost in recovering it?}

Established methods exploit alternative generations through self-consistency
voting~\cite{selfconsistency}, verifier-based best-of-$n$ selection~\cite{ref3},
greedy-inclusive candidate pools~\cite{hedgedsampling}
and allocation of inference-time computation across generation, verification
and search~\cite{testtime,inferencescaling,samplescrutinize}. Their benefits
depend on candidate pools, scoring interfaces and computation
budgets~\cite{verificationpayoff}. SPLIT uses measured verifier errors to allocate
a budget across generation and verification~\cite{split}. Explicit Strategy
Verification (ESV) measures repairs and regressions when a checker can overturn
a majority vote~\cite{esv}. SEVRA learns when to invoke verification and repair,
tracking harmful answer changes and the cost of intervention~\cite{sevra}.
These studies already establish the importance of selection and intervention
errors. We examine a fixed two-candidate decision: whether one sampled
answer should displace greedy, and whether requiring a score margin improves
the correction--harm balance over choosing the higher-scored answer.

SAR pairs a frozen generator's greedy
response with one independent sample. An external verifier scores both completed
responses and replaces greedy only if the sample exceeds it by a prespecified
or development-selected margin.
We implement SAR with the Jev verifier~\cite{ref2}, calling this instance
\method{}. Every returned token comes from the generator; its weights and
internal decoding remain unchanged. Retaining greedy near score ties makes the
correction--preservation trade-off directly comparable with highest-score
selection on the same candidates and judgments.

Our contribution is a controlled empirical characterization of the choices
within this two-candidate setting: candidate construction, replacement margin
and grading contract. Prospective Granite comparisons yield gains of 2.05--5.02 percentage
points, and a common GSM8K protocol extends numeric-answer gains to Granite,
Phi and Qwen. The controlled comparisons reveal why these gains alone do not
identify the preferred selection rule. On a reused ARC answer bank, raising
Jev's margin reduces harmful replacements from 50 to 6 while accuracy changes
from 70.44\% to 70.38\%. Substantially different preservation behavior can
therefore accompany similar observed accuracy. On identical candidates and
judgments, development-selected margins nevertheless have no established
advantage over highest-score selection under the tested
correction--harm loss. Grading requirements can also reverse the comparison
with voting, and deployment measurements identify cases where voting or a larger
backbone is preferable on the measured workload. Together, these findings distinguish improvement over
greedy from a justified choice of inference policy: candidate complementarity,
which errors matter, and resource constraints must be considered separately.

\section{Related work}
\paragraph{Sampling and selection.}
The relevant comparison is how additional generations are used, not whether
sampling can expose another correct answer. Verifier-based selection~\cite{ref3} ranks generated solutions, while
self-consistency~\cite{selfconsistency} aggregates sampled answers. Test-time
scaling studies how to allocate generation, voting, verification and search
across models and budgets~\cite{testtime,inferencescaling}.
Iyengar's SPLIT~\cite{split} fits a model of candidate success and verifier errors
from a labelled pilot to choose generators, sample counts and verification
settings under a budget.
Zhao et al.~\cite{samplescrutinize} jointly scale candidate pools and
self-verification, measuring verification conditional on candidate availability
and using a score band for pairwise tie-breaking. Lu et
al.~\cite{verificationpayoff} relate solver--verifier interactions and verifier
errors to rejection-sampling gains. Khairi et al.~\cite{hedgedsampling} include
greedy outputs in sampled candidate pools to hedge against sample degradation.
Our setting fixes one greedy response as the incumbent and one sample as its
alternative. The margin therefore controls whether to replace an existing
answer, rather than which candidates enter a larger comparison pool. We study
the resulting corrections and damage, including the difference from
highest-score selection on exactly the same pair and judgments. This comparison
holds generation and scoring work fixed; it does not optimize their allocation.

\paragraph{Preserving an existing answer.}
Agrawal et al.~\cite{esv} study ESV, which checks the reasoning of distinct
answers from four samples and can retain their majority answer when verification
does not identify a preferred candidate. They report repairs and regressions,
formulate a development-based likelihood-ratio criterion for overturning the
vote, and find that free-form adjudication by the same checker outperforms their
structured verification. Thus, preserving an incumbent and counting both error
directions are already explicit concerns in answer selection. We test a
different retention rule: a score margin between one greedy answer and one
sample. The empirical comparison holds both candidates and their scores fixed
while changing this margin, then examines how grading alters the resulting
trade-off and comparisons with voting.
Dip et al.'s SEVRA~\cite{sevra} learns when to retain a frozen solver's answer
or invoke verification and repair from the attempt and serving metadata.
It measures helpful fixes, harmful flips and token use; a longer initial solve
offers a better observed token--accuracy trade-off on its mathematical tasks.
That controller decides whether to perform another generation. SAR instead
generates both independent candidates before deciding whether to replace greedy;
its margin comparison isolates acceptance on an already scored pair.

\paragraph{Reliability of model judgments.}
Candidate presentation can affect the judgments used for selection.
Wang et al.~\cite{positioncalibration} identify positional bias and average
identity-mapped scores across both candidate orders. Liu et
al.~\cite{positionstable} retain a directional judgment only when both orders
select the same response. These established controls motivate examining the
reliability of a replacement decision as well as the scores themselves.
Our analysis distinguishes a changed selection from a changed correctness
outcome, and counts the additional calls required by presentation controls.

\paragraph{Evaluation contracts and selection.}
The Goodhart Mirage~\cite{goodhart} finds that benchmark-grader errors can
distort model rankings and apparent best-of-$n$ gains, using a sandbox-based
reference evaluator with human review that itself retains labeling uncertainty.
Cheng and Liu~\cite{convention} trace financial-document answer-selection
failures to reporting conventions and reference-answer inconsistencies.
These studies reinforce the need to examine what a grade measures. Our
strict-choice, format-tolerant and numeric readouts test different requirements
on saved answers; their differences do not by themselves establish erroneous
reference labels or validated semantic correctness.

\paragraph{Verification and self-correction.}
Self-correction produces a revision conditioned on an earlier answer or critique.
Huang et al.~\cite{huang2024selfcorrect} show that this can fail without external
feedback in their reasoning settings; Zhang et al.~\cite{ref4} train refinement
and use stronger verification to decide when to revise. Process
supervision~\cite{process} instead evaluates intermediate steps.
These approaches differ from selecting between independently completed answers.
Prover-verifier deliberation~\cite{pvd} uses dialogue for selective prediction,
whereas conformal cascades~\cite{conformal} calibrate deferral across model tiers.
Their output contracts differ from returning one of two completed responses;
SAR measures replacement errors empirically rather than inheriting a guarantee
from another selective procedure.

\section{Selective answer replacement}\label{sec:method}
\begin{figure}[!htbp]
\centering
\includegraphics[width=\linewidth]{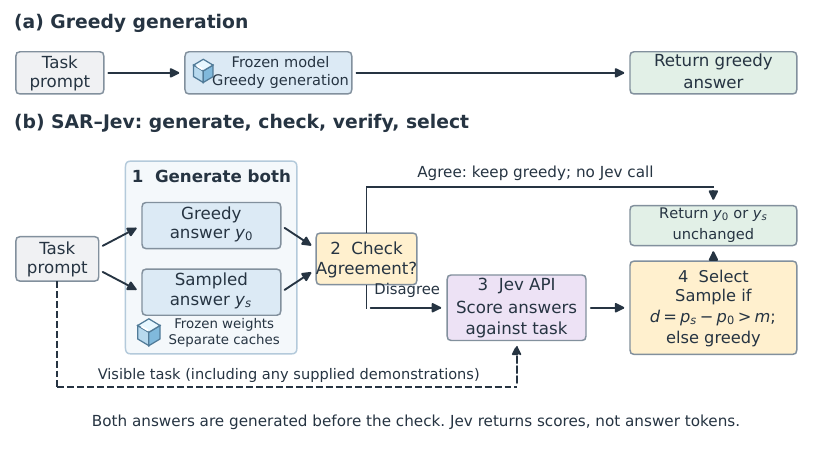}
\caption{Greedy generation (top) and selective answer replacement (bottom).
Blue: frozen generator; yellow: controller; purple: external verifier; green:
returned response. Both candidates exist before the agreement check. The dashed
path supplies the visible task to Jev. Here $y_0,y_s$ are the greedy and sampled
responses, $p_0,p_s$ their verifier scores, $d=p_s-p_0$ the score advantage,
and $m$ the required replacement margin.}
\label{fig:architecture}
\end{figure}

Given a prompt, SAR first obtains the frozen model's greedy answer and one
independently sampled answer. If they agree under the study's stated rule,
it returns greedy. Otherwise, a verifier scores the two completed responses
against the task, and a controller replaces greedy only when the sample's score
clears a fixed margin. The returned response is one of the two originals:
verification neither edits its tokens nor updates the generator.
Figure~\ref{fig:architecture} shows the complete flow for SAR--Jev.

\subsection{Candidate construction}
For task prompt $x$, the model generates complete token sequences: greedy
response $y_0$ and independent sample $y_s$.
Sampling uses temperature $0.7$, top-$p$ $0.95$, top-$k$ $50$ and
question-derived seeds.
Both start from the same prompt with separate caches; the sample neither
continues nor revises the greedy answer.

\subsection{Verification of completed answers}
Exact text equality retains $y_0$ without verification. The focused
multiple-choice study also skips identical valid parsed choices. Otherwise,
Jev receives the visible task and anonymous candidates in counterbalanced order,
without reference answers, test results or hidden states. The task rubric asks
whether each response fulfills the request and its constraints, disregarding
explanation style; demonstrations accompany tasks that use them.
Observed service version \texttt{jev-1.13.0} returns scores $p_0,p_s\in[0,1]$,
which are not calibrated correctness probabilities.

\FloatBarrier
\subsection{Selective replacement rule}
After mapping scores back to candidate identities, let $d=p_s-p_0$ be the
sample's score advantage and $m\in[0,1]$ the acceptance margin. The controller applies
\begin{equation}
 y_{\mathrm{out}} =
 \begin{cases}
 y_s, & \text{if the candidates disagree and }d>m,\\
 y_0, & \text{otherwise.}
 \end{cases}
 \label{eq:accept}
\end{equation}
The strict inequality retains greedy on ties. At $m=0$, the rule selects the
higher-scored response; at $m=1$, it always retains greedy. The fixed-margin policy
uses $m=0.05$, fixed without development-set optimization.
The mathematical study separately tests a margin selected on development data
and frozen before test generation (Section~\ref{sec:margin-design}).
A separate fixed-bank comparison selects a margin for each of three verifiers
before collecting new evaluation judgments (Section~\ref{sec:decision-design}).
A positive margin favors retaining greedy near ties, but does not guarantee preservation or
optimal accuracy. Jev generates no answer text. Invalid judgments are execution
failures, not scored fallbacks (Appendix~\ref{app:reproduction}).

\subsection{Correction opportunity and damage}
A correction replaces an incorrect initial answer with a correct alternative;
a harmful replacement does the reverse. With $F$ corrections and $D$ harms
among $N$ equally weighted pair decisions, the accuracy gain is
\begin{equation}
 \Delta_{\mathrm{pp}}=100(F-D)/N.
 \label{eq:gain-decomposition}
\end{equation}
Let $U$ count pairs where only the alternative is correct, $V$ pairs where
only the initial answer is correct, and $G$ all initially correct decisions.
Then $U/N$ is correction opportunity, $F/U$ is correction recall, $D/V$ is
harmful acceptance, and $1-D/G$ is correct-answer preservation. Overall damage
$D/N$ uses a different denominator. Net oracle-headroom capture $(F-D)/U$
measures how much available gain remains after damage. These quantities are
measured against the relevant initial answer; always retaining it preserves
every success but recovers no error.
Ratios with a zero denominator are undefined, rather than assigned zero.
For tasks with unequal case weights, we use the corresponding weighted event
sums under the original scorer; raw counts are not substituted for a macro score
(\extendedresults{weighted candidate accounting}).

\section{Experimental Setup}\label{sec:evaluation}
The studies ask whether useful alternatives exist, whether selection recovers
them, how often it discards a correct answer, and whether the gains transfer or
justify their cost. Choice and mathematics evaluations test transfer across
generators; fixed-answer comparisons isolate candidate construction, verifier
choice and acceptance. Exploratory tasks test breadth, and deployment
measurements compare practical alternatives. Prospective evaluations and
controls on previously evaluated answer banks have distinct evidence roles;
Appendix~\ref{app:reproduction}
summarizes their populations and protocol status in Table~\ref{tab:study-overview}.
Policies within a comparison
share prompts, per-candidate token ceilings and an evaluator separate from the
verifier. The benchmark recipes adapt IBM's settings rather than reproduce its
model card exactly (Table~\ref{tab:protocol}).

\subsection{Generators, tasks and grading}
\label{sec:confirmation-design}\label{sec:family-design}\label{sec:math-design}
The Granite choice evaluation uses frozen 32-bit floating-point (FP32) Granite 4.0-1B~\cite{ref1} and
4.2-3B~\cite{granite3b} on ARC-Challenge test~\cite{arc} and CommonsenseQA
validation~\cite{csqa}, with 1,069 and 1,221 questions per model, respectively.
ARC excludes 103 previously used project questions; this exposure check does
not establish absence from pretraining. Each question
has one greedy answer and three seeded samples, evaluated as three separate
two-candidate decisions sharing greedy, not best-of-three selection. Zero-shot
prompts request a short explanation and final answer letter; a strict final-line
parser scores the choice. Generation has a 4,096-token context ceiling and
512 new tokens, with 3B thinking disabled.

Qwen3.5-4B~\cite{qwen_generator} and Phi-4-mini-instruct~\cite{phi_generator}
use the same choice-task prompts, seeds, rubric and margin, with bfloat16 (BF16) precision
and Qwen thinking disabled. A token-verified terminal-control cleanup restores
Qwen's strict readout. Phi also requires post-hoc readouts admitting inline
labels and exactly matching option text; strict results remain reported, and
all readouts apply symmetrically to every policy without regenerating answers
(Appendix~\ref{app:family}).

The prospective GSM8K study~\cite{ref3} tests Granite, Phi and Qwen under a
common BF16 zero-shot protocol with 1,024 new tokens on all 1,319 test questions.
Its primary endpoint is
the exact numeric value after one explicit \texttt{Final answer:} marker.
Separate format and joint endpoints assess the requested final line, not the
derivation's correctness. Invalid and length-limited outputs remain in the
denominator. This protocol uses a previously studied public benchmark;
it is distinct from the exploratory FP32 eight-shot GSM8K evaluation
(Appendix~\ref{app:math}).

\subsection{Comparisons and controlled changes}
\label{sec:pair-design}\label{sec:decision-design}
Each comparison addresses a competing explanation for improvement: raw samples
test candidate quality, highest-score selection tests the margin, changing the
verifier tests scoring, and voting or a larger model tests alternative uses of
inference resources. Table~\ref{tab:control-overview} defines the policies. Vote-3 uses
three samples; the pair oracle uses reference labels and is not deployable.
Highest-score selection uses the same pair and judgments as SAR with zero
margin, retaining the incumbent on ties. Only this within-verifier margin
comparison holds both generation and scoring work fixed.

\begin{table}[htbp]
\centering\small
\caption{Policies and generation budgets. Outputs count complete generator
responses, excluding verifier work and structured-readout continuations.
Within each verifier study, margin rules reuse candidates and judgments.}
\label{tab:control-overview}
\begin{tabularx}{\linewidth}{@{}lr>{\raggedright\arraybackslash}X>{\raggedright\arraybackslash}X@{}}
\toprule
Policy & Outputs & Decision rule & Comparison\\
\midrule
Greedy & 1 & Return greedy response & Baseline\\
Sample & 1 & Return sampled response & Candidate quality\\
Vote-3 & 3 & Vote over sampled choices & Voting versus verification\\
SAR--Jev & 2 & Hosted Jev; fixed margin & Evaluated acceptance policy\\
Development-selected & 2 & Same scores; fitted margin & Held-out correction--harm test\\
Highest-score pair & 2 & Same Jev scores; zero margin & Acceptance-margin control\\
Open verifier & 2 & Open model; same margin & Verifier transfer\\
Direct Jev & 0 & Jev chooses a supplied option & Verifier decision capability\\
\bottomrule
\end{tabularx}

\end{table}

\paragraph{Development selection.}\label{sec:margin-design}
Before GSM8K test generation, 256 shared training questions select one margin
from $\{0,0.025,0.05,0.075,0.10,0.20,1\}$ by minimizing
\begin{equation}
 \mathcal{L}_m(3)=\frac{(U-F_m)+3D_m}{N},
 \label{eq:math-loss}
\end{equation}
where $U-F_m$ counts missed available corrections and $D_m$ harmful replacements.
We pool the three generators equally and break exact ties toward the larger
margin. The illustrative harm cost of three is prespecified, not estimated
from an application. This selects $m=0.075$, frozen before test generation;
no model weights change.

\paragraph{Candidate construction and verifier choice.}
The candidate-construction control compares greedy/sample (GS) with cyclic
sample/sample (SS) pairs from the complete GSM8K banks. Jev judgments are
collected separately from the prospective evaluation and interleaved across
both constructions. They use the same
rubric and 0.05 margin, with independently counterbalanced pair positions and
call order. A pinned Qwen3-4B open verifier repeats the construction comparison
using complete-pair binary-logit scoring. Its interaction with Jev is the
difference between their SS-minus-GS effects, not absolute verifier accuracy
(Appendix~\ref{app:pair-construction}).

A separate comparison collects fresh Jev, full 27B Clef~\cite{clef} and OpenAI
Decisions \texttt{gpt-6-luna}~\cite{openai-decisions} scores on identical GS
pairs from all three GSM8K generators and the Granite 1B ARC cohort.
Each verifier independently selects margin 0.20 on the shared GSM8K development
questions using Equation~\ref{eq:math-loss}. The margins are frozen before
collecting evaluation judgments, with generation and baseline evaluation
already complete;
ARC receives the selected rules without tuning. Both responses can score as
correct or incorrect. These controls add judgments, not generator calls or
independent benchmark replications (Appendix~\ref{app:decision-transfer}).

\subsection{Breadth and practical comparisons}
Exploratory Granite 1B evaluations cover instruction following, reasoning,
mathematics, knowledge, languages, code, tool use and automated safety
classification (Tables~\ref{tab:accuracy} and~\ref{tab:breadth}). IFEval averages
three paired draws; BFCL applies selection at successive conversation steps.
Shared translations, variants and expanded tests stay grouped. MMMLU covers
six complete translations plus reused English, a scope restricted after
generation (Appendix~\ref{app:coverage}).

Direct Jev selects supplied options on 500 ReClor~\cite{ref12} and 651
LogiQA~\cite{ref11} questions under four option rotations. This tests verifier
capability separately from generating text; free and constrained-choice
readouts share drafts. Candidate-order controls compare fresh repeats and
reversals with primary judgments. Saved Granite ARC/CSQA pairs also receive open-verifier
scores. Finally, a warm serial deployment study regenerates five policies on
100 shared, previously evaluated questions, with three rounds per policy and
backbone on A100 hardware (Appendix~\ref{app:practical}).

\paragraph{Hardware and execution.}
The Granite choice evaluation uses four 16 GB T4 workers. Independent-family
transfer and the common mathematical study use two 24 GB L4 workers; the open
mathematical verifier uses two 24 GB A10G workers. Isolated deployment uses one
80 GB A100 per fresh process. These are study allocations, not a statement that
SAR requires multiple GPUs to serve one request. Appendix~\ref{app:compute}
reports runtime versions, broader-study devices and measured memory peaks;
nominal device capacity is distinct from allocated memory and minimum serving
requirements.

\section{Results and Analysis}
The analysis moves from candidate quality to selection behavior and practical
value. We first separate available corrections from those recovered and from
correct answers lost. Cross-generator and task comparisons establish where
this pattern recurs. Holding responses fixed then isolates the effects of
candidate construction, verifier choice, acceptance margin and grading.
Finally, voting, larger-model and deployment comparisons show whether improving
on greedy also makes replacement an attractive use of inference resources.

\subsection{Evaluation criteria and uncertainty}\label{sec:uncertainty}
Gains are absolute percentage points (pp). Paired resampling groups shared
questions, translations and variants and retains task weights. Tests assume
independent source clusters and exchangeable paired outcomes under the null.
Confidence intervals (CIs) quantify variation under source-case resampling;
the recorded finite-cohort scores themselves are descriptive quantities.
Pointwise 95\% intervals condition on recorded outputs, grades, judgments and
fixed policies; they exclude grader error and future sampling or service
variation. Holm correction adjusts $p$-values, not interval limits~\cite{dror,holm}.

Prospectively specified comparisons and exploratory analyses retain separate
test families; their adjustments do not account for the wider research search.
Other readouts and diagnostics remain descriptive.
Appendix~\ref{app:statistics} specifies the families, adjustments and resampling
procedures. Reference labels are withheld from generation and verification;
answer-free records support replay.

\subsection{What corrective opportunity does one sample provide?}\label{sec:availability}
\paragraph{Granite choice accuracy.}
Verifier selection from greedy and one sampled alternative improves final-choice
accuracy on all four Granite choice comparisons. The prespecified comparisons yield gains over greedy of
\ConfirmCsqaThreeGain{}--\ConfirmArcOneGain{} pp, with primary Holm-adjusted
$p\approx0.0004$ and positive gains in every recorded draw
(Table~\ref{tab:confirmation}). The prespecified strict and lenient parsers agree;
the secondary formatting analysis below is separate.
The raw sample is less accurate than greedy in every one of these comparisons.
Its useful contribution comes from successes on questions greedy misses,
which the candidate-state analysis below measures directly.

\begin{table}[htbp]
\centering\small
\caption{Prospective Granite choice evaluation: strict final-choice accuracy (\%).
ARC has 1,069 questions per model; CSQA has 1,221. Sample and SAR--Jev average
three paired draws against one shared greedy answer. Gain is SAR--Jev minus
greedy in percentage points, with a question-paired 95\% CI. Vote-3 has a
different resource budget.}
\label{tab:confirmation}
\begin{tabularx}{\linewidth}{@{}Xrrrrr@{}}
\toprule
Task / model & Greedy & Sample & Vote-3 & SAR--Jev & Abs. $\Delta$ (pp) [95\% CI]\\
\midrule
ARC / 1B & 66.23 & 64.33 & 70.72 & 71.25 & +5.02 [4.02, 6.05]\\
ARC / 3B & 83.91 & 83.63 & 84.85 & 86.81 & +2.90 [2.12, 3.74]\\
CSQA / 1B & 48.89 & 46.76 & 62.90 & 52.99 & +4.10 [3.22, 5.02]\\
CSQA / 3B & 73.05 & 71.39 & 73.55 & 75.10 & +2.05 [1.28, 2.84]\\
\bottomrule
\end{tabularx}

\end{table}

\begin{figure}[htbp]
\centering
\includegraphics[width=\linewidth]{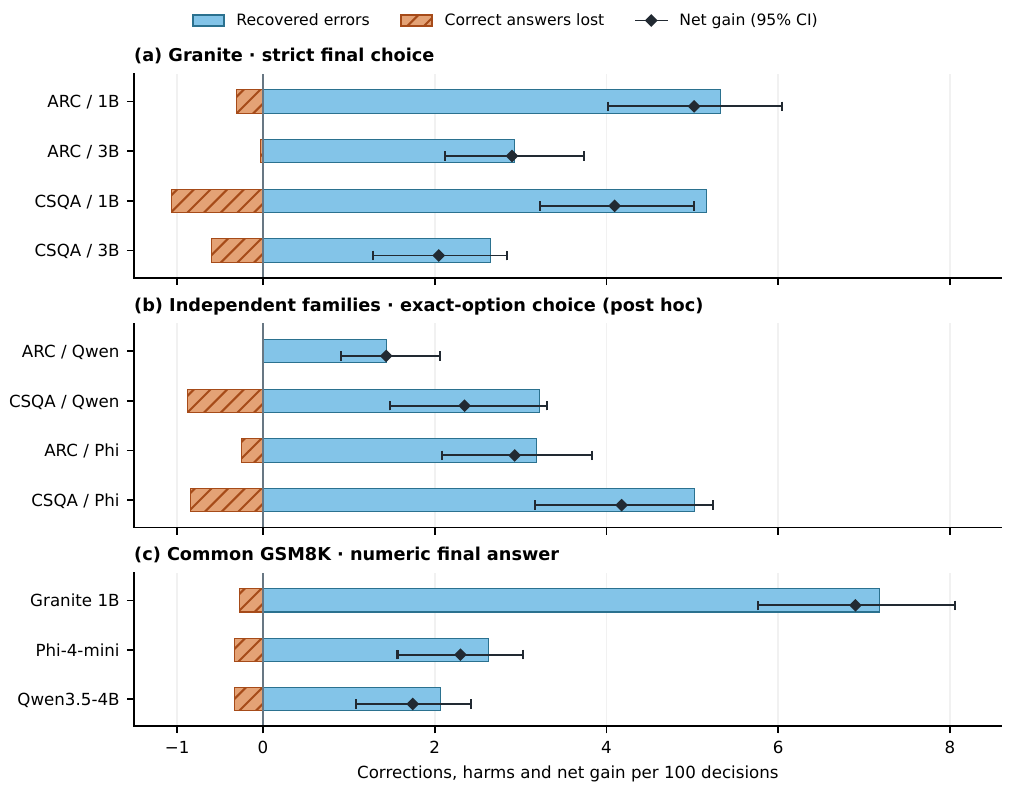}
\caption{Accepted replacements that recover errors (wrong initial answer to
correct alternative), harmful replacements (correct initial answer to wrong
alternative) and net gain under the
fixed 0.05 greedy/sample policy. Bars show descriptive counts per 100 pair decisions; diamonds and
whiskers show net gains and existing pointwise 95\% question-bootstrap
intervals. Three draws share each question. Panels retain separate study and
grading contracts; the common exact-option readout in (b) is post hoc, and
Qwen's values match its corrected strict scores. Zero observed harm is not a
zero-risk bound. The mathematical panel uses prospective-evaluation judgments;
the candidate-construction control collects separate judgments.}
\label{fig:recovery-damage}
\end{figure}

\paragraph{Candidate opportunity and recovery.}
The same positive gain can conceal different correction and damage rates.
Pairs with two correct or two incorrect responses cannot change binary
accuracy through selection alone. The informative cases are those where only
one candidate is correct: they separate an available fix from a success at risk.
Thus, the pair's oracle ceiling measures an opportunity supplied by generation,
not a score that a deployable verifier is assumed to attain.
Figure~\ref{fig:recovery-damage} separates these components under the fixed
0.05 rule across the three main study contracts. Preservation intervals and
all four candidate states remain in Tables~\ref{tab:primary-preservation},
\ref{tab:family-preservation} and~\ref{tab:confirmation-states}.

On 1B CSQA, samples supply 411 available fixes: Jev recovers 189, misses 222
and damages 39 correct answers. Among the four Granite choice comparisons, this
condition offers the most correction opportunity but captures only
\ReplacementCsqaOneNetCapture{}\% of the available correction headroom after
accounting for harm. ARC 3B captures
\ReplacementArcThreeNetCapture{}\% despite offering fewer available corrections.
The contrast separates a shortage of useful alternatives from failure to recover
those already present (Table~\ref{tab:opportunity}). The 39 harms on CSQA 1B
occur among 1,791 initially correct pair decisions, whereas net accuracy uses all
3,663 decisions; preservation and total accuracy therefore have different
denominators. Appendix~\ref{app:candidates} extends the decomposition to broader tasks with
their original metric weights; score agreement with final-line grades is
reported separately from semantic correctness.

\subsection{Do gains transfer across generators and tasks?}\label{sec:transfer}
\paragraph{Independent generator families.}\label{sec:family-results}
Qwen gains \FamilyQwenArcGain{} pp on ARC and \FamilyQwenCsqaGain{} pp on
CSQA after terminal-control cleanup, identically under all three readouts.
Phi gains \FamilyPhiArcGain{} and \FamilyPhiCsqaGain{} pp under the post-hoc
exact-option readout. All four pointwise intervals exclude zero under that
contract (Table~\ref{tab:family-transfer}).

\begin{table}[htbp]
\centering\small
\setlength{\tabcolsep}{4pt}
\caption{Independent-family accuracy (\%) on 1,069 ARC and 1,221 CSQA questions
per model; paired draws and gain intervals follow Table~\ref{tab:confirmation}.
The common exact-option readout is post hoc. Qwen scores match its corrected
strict parser; Phi's other readouts appear in Table~\ref{tab:family-readouts}.
Vote-3 uses three samples.}
\label{tab:family-transfer}
\begin{tabularx}{\linewidth}{@{}Xrrrrrl@{}}
\toprule
Generator / task & $n$ & Greedy & Sample & Vote-3 & SAR--Jev & Abs. $\Delta$ (pp) [95\% CI]\\
\midrule
Qwen / ARC & 1,069 & 93.55 & 93.83 & 94.39 & 94.98 & +1.43 [0.90, 2.06]\\
Qwen / CSQA & 1,221 & 77.56 & 76.33 & 77.89 & 79.91 & +2.35 [1.47, 3.30]\\
Phi / ARC & 1,069 & 87.00 & 86.28 & 88.03 & 89.93 & +2.93 [2.09, 3.84]\\
Phi / CSQA & 1,221 & 72.73 & 71.53 & 73.63 & 76.90 & +4.18 [3.17, 5.24]\\
\bottomrule
\end{tabularx}

\end{table}

Corrections exceed damage in each cohort (Figure~\ref{fig:recovery-damage};
Table~\ref{tab:family-preservation}). Phi trails Vote-3 under strict and
inline-label grading but exceeds it under exact-option grading; Qwen's point
scores exceed Vote-3 throughout. The change in Phi's ranking makes the grading
contract consequential to the comparison.

\paragraph{Numeric-answer transfer.}\label{sec:math-results}
The fixed 0.05 rule improves numeric-answer accuracy on all three GSM8K
generators, with positive paired intervals and Holm-adjusted $p<0.0001$ in
that study's separate test family (Table~\ref{tab:math-accuracy}).
The numeric gain need not imply an equal improvement in output compliance:
Phi's joint numeric-and-format success rises only from \MathPhiGreedyJoint{}\%
to \MathPhiFixedJoint{}\%; zero-margin selection yields \MathPhiZeroJoint{}\% under that joint endpoint
(Table~\ref{tab:math-policies}). The raw sample is weaker than greedy for Phi
and stronger for Granite and Qwen, while selection improves on each raw sample.

\begin{table}[htbp]
\centering\small
\setlength{\tabcolsep}{4pt}
\caption{Prospective GSM8K numeric-answer accuracy (\%), 1,319 questions per
model. Sample and margin policies average three separately evaluated pairs
sharing greedy; Vote-3 uses all three samples. The common development-selected margin
is 0.075. No policy modifies a generated response.}
\label{tab:math-accuracy}
\begin{tabularx}{\linewidth}{@{}Xrrrrrr@{}}
\toprule
Generator & Greedy & Sample & Vote-3 & $m=0$ & $m=0.05$ & $m=0.075$\\
\midrule
Granite 4.0 1B & 70.89 & 72.28 & 76.12 & 77.81 & 77.79 & 77.81\\
Phi-4-mini & 89.92 & 89.54 & 91.66 & 92.14 & 92.22 & 92.19\\
Qwen3.5-4B & 91.81 & 92.19 & 93.63 & 93.56 & 93.56 & 93.53\\
\bottomrule
\end{tabularx}

\end{table}

\paragraph{Exploratory task breadth.}
Executable tests provide a separate check beyond multiple-choice answer-line
grading. BigCodeBench supplies this comparison. Greedy and
the sample pass \CodeAttribNative{} and \CodeAttribSample{} of
\CodeAttribCases{} tasks. The sample supplies \CodeAttribOpportunity{} available
corrections; Jev recovers \CodeAttribFixes{}, misses \CodeAttribMissed{} and harms
\CodeAttribDamage{}, yielding \CodeAttribSelected{} passing programs:
$+\CodeAttribGain{}$ pp (Table~\ref{tab:candidates}; \extendedresults{complete candidate states}).
The selected pass rate remains \CodeAttribScore{}\% under the cached-dependency
contract.

Other gains include $+3.27$ pp on strict IFEval, $+4.32$ on the separate
FP32 eight-shot GSM8K protocol and $+4.29$
on MMLU, with positive gains on MMLU-Pro, INCLUDE and the six MMMLU
translations. Tables~\ref{tab:accuracy} and~\ref{tab:breadth} retain every
endpoint and interval without pooling different metrics. GPQA Main reaches
18.08\%, below the 25\% uniform-choice reference. BFCL retains zero complete successes
on 800 multi-turn cases under every policy, and irrelevance detection
declines from 74.91\% to 72.50\%. GPQA and both automated safety contrasts
have 99.5\% bands including zero. FACTS remains exploratory because its AI
grader failed the prespecified reliability threshold (Appendix~\ref{app:facts}).

\subsection{How does selection change on fixed answer banks?}\label{sec:selection-controls}
Transfer across generators changes which answers are available. Here we reuse
the generated responses to examine the separate roles of pair construction and verifier choice;
Section~\ref{sec:preservation} then examines the acceptance rule. A supplied-choice control tests verifier
decision capability without requiring it to generate an answer.
\paragraph{What changes when both candidates are samples?}
Two samples provide higher numeric oracle availability than greedy plus one
sample in all three GSM8K banks (Table~\ref{tab:pair-construction}). Interleaved Jev
selection recovers an advantage of \PairGraniteGain{} pp on Granite and
\PairQwenGain{} pp on Qwen; both pass the three-test Holm adjustment. Phi's
\PairPhiGain{}-point numeric difference remains inconclusive. This exposed-bank
control shows that including greedy is not uniformly preferable at a fixed
candidate count; it does not establish a generally superior generation budget.

\begin{table}[htbp]
\centering\small
\setlength{\tabcolsep}{3pt}
\caption{Candidate construction on 1,319 saved GSM8K questions per model.
GS: greedy plus one sample; SS: two samples. Numeric accuracy is in percent;
Jev results use interleaved construction-control judgments and margin 0.05. Oracles use reference grades
and cannot be deployed. The SS$-$GS gain has a pointwise question-paired
95\% interval; all three pairs per question stay grouped.}
\label{tab:pair-construction}
\begin{tabularx}{\linewidth}{@{}Xrrrrl@{}}
\toprule
Generator & GS oracle & SS oracle & GS Jev & SS Jev & SS$-$GS (pp) [95\% CI]\\
\midrule
Granite 1B & 78.85 & 80.19 & 77.81 & 79.08 & +1.26 [0.28, 2.20]\\
Phi-4-mini & 93.00 & 93.71 & 92.17 & 92.60 & +0.43 [-0.13, 0.99]\\
Qwen3.5-4B & 94.44 & 95.07 & 93.53 & 94.44 & +0.91 [0.35, 1.49]\\
\bottomrule
\end{tabularx}

\end{table}

The preferred construction changes when output requirements matter. Phi's joint
correctness-and-format success falls from \PairPhiJointGS{}\% with GS to
\PairPhiJointSS{}\% with SS; Granite's joint difference is unresolved despite
its numeric gain. Qwen retains its gain under the joint endpoint
(Table~\ref{tab:pair-endpoints}). The comparison therefore favors neither
construction across all tested contracts. Corrections and harms relative to
each construction's own incumbent are distinct from changes between their
selected answers (Table~\ref{tab:pair-mechanism}).

\paragraph{Open verifier on the same mathematical pairs.}
Open scores below Jev in the interleaved construction control for both GSM8K constructions
(Table~\ref{tab:open-pair-main}). Its three numeric construction effects and
three interactions with Jev are unresolved after the six-test Holm adjustment.
This uncertainty does not imply equal absolute verifier accuracy. Phi's joint
correctness-and-format decline under SS is larger with Open, despite almost
unchanged numeric accuracy (Table~\ref{tab:open-pair-endpoints}).

\paragraph{Open verifier on choice tasks.}
On the saved Granite ARC/CSQA pairs, Qwen3-4B scoring yields smaller gains than Jev on all four sets,
retaining 13.33--43.01\% of its gain; both CSQA intervals include zero
(Table~\ref{tab:open-verifier}). This tests one scoring interface and unchanged
margin, whose meaning can vary across verifier score scales.

\paragraph{Transfer across decision verifiers.}
Jev, Clef and Luna selection each improve on greedy in all four evaluated
cohorts (Table~\ref{tab:decision-transfer-main}). Development-selected gains
range from 1.14 to 6.22 pp, with positive descriptive paired intervals in all
twelve comparisons. The effect is therefore not confined to Jev on these
answers. Jev has the highest selected point accuracy on Granite and Phi;
Clef has the highest on Qwen. These rankings compare the tested interfaces,
not matched provider computation.

\begin{table}[htbp]
\centering\small
\setlength{\tabcolsep}{5pt}
\caption{Decision-verifier transfer on identical saved greedy/sample pairs.
Rates are numeric GSM8K or strict final-choice ARC accuracy (\%), averaging
three pairs per question. Each provider independently selects margin 0.20
on the shared development cohort. GSM8K has 1,319 questions per generator;
ARC has 1,069 Granite questions. All returned text remains from the generator.
Paired gain intervals and correction/harm counts are in
Table~\ref{tab:decision-transfer-effects}.}
\label{tab:decision-transfer-main}
\begin{tabularx}{\linewidth}{Xrrrrr}
\toprule
Generator / task & $n$ & Greedy & Jev & Clef & Luna \\
\midrule
Granite / GSM8K & 1,319 & 70.89 & 77.10 & 76.60 & 75.31 \\
Phi / GSM8K & 1,319 & 89.92 & 91.91 & 91.84 & 91.05 \\
Qwen / GSM8K & 1,319 & 91.81 & 93.45 & 93.56 & 93.10 \\
Granite / ARC & 1,069 & 66.23 & 70.38 & 69.88 & 67.95 \\
\bottomrule
\end{tabularx}

\end{table}

Section~\ref{sec:preservation} compares these margins with highest-score
selection on the same pairs and judgments.

\paragraph{Direct verifier capability.}
Direct Jev scores 95.90\% on ReClor and 71.35\% on LogiQA, above every Granite
pipeline (Table~\ref{tab:focused}). It chooses supplied options; SAR--Jev also
returns generated text. Within the generator pipelines, guided gains persist
under both free and structured readout, though structured LogiQA reaches only
38.48\%. Formatting alone therefore does not account for the guided gain.
A separate masked model-based review finds explanation errors; final-choice
gains do not establish better rationales (Appendix~\ref{app:answer-quality}).

\subsection{How do acceptance and grading affect preservation?}\label{sec:preservation}
SAR--Jev exceeds the raw sample on all four primary comparisons and thirteen
broader endpoints; simply returning another answer does not explain the gains.
Fair-coin and oracle results appear in Tables~\ref{tab:confirmation-controls}
and~\ref{tab:candidates}.

\paragraph{Score-gap discrimination.}
Conditional score-gap discrimination is measured by the normalized area under
the recovery--harmful-acceptance curve (AUC), ranging from zero to one.
Under strict final-line grading, CSQA1B has the lowest AUC,
\GapCsqaStrictAuc{}. A post-hoc parser also accepts a terminal inline
\texttt{Final answer: X}; regrading the same responses raises its AUC to
\GapCsqaTolerantAuc{} without changing Jev's scores. The recovery and harmful acceptance
curves in the \extendedresults{score-gap diagnostics} characterize this grading
sensitivity rather than isolate a semantic cause.

\paragraph{The positive-margin control.}
The margin's value must be judged against selecting the higher-scored answer
from the identical pair. This zero-margin replay retains greedy on ties and
exact-text skips. Compared with this rule, margin 0.05 has no
consistent accuracy advantage: all eight primary strict/tolerant difference
intervals include zero (Table~\ref{tab:primary-margin}). This does not establish
equivalence. On strict CSQA1B, 0.05 forgoes \PrimaryCsqaLostFixes{} corrections
while avoiding \PrimaryCsqaAvoidedHarm{} harms.

Independent-family results likewise show no consistent advantage over zero
(Table~\ref{tab:family-controls}). Across exploratory endpoints, 0.05 scores
higher on \MarginHigher{}, lower on \MarginLower{} and equally on
\MarginTied{}. The cost of missed corrections relative to harm determines
which trade-off is preferable; the saved-pair analysis in
Appendix~\ref{app:margins} illustrates this dependence without fitting an
application preference.

\begin{figure}[htbp]
\centering
\includegraphics[width=\linewidth]{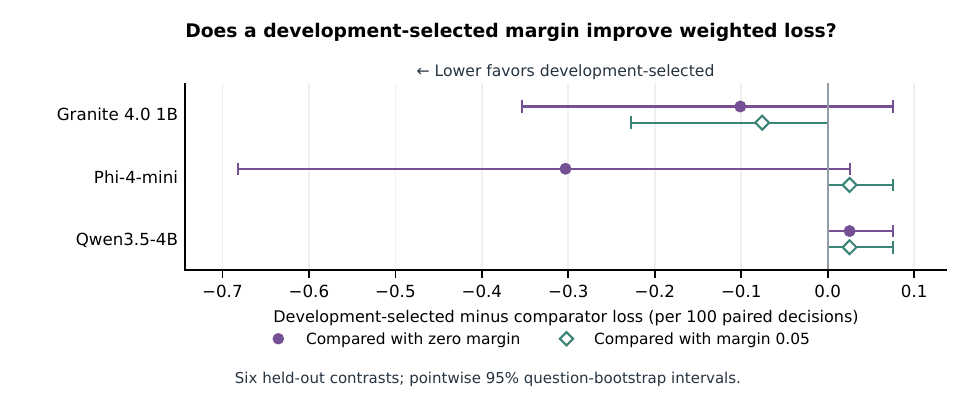}
\caption{Held-out correction--harm loss for the development-selected 0.075
margin versus zero and 0.05 on GSM8K, with 1,319 questions per model.
Loss counts missed available corrections plus three times harmful replacements,
divided by the number of pair decisions (Equation~\ref{eq:math-loss}).
Differences are per 100 paired decisions;
negative values favor the development-selected margin. Whiskers are existing
pointwise 95\% question-bootstrap intervals, retaining three draws per question.
None of these six loss tests passes the prespecified nine-test Holm adjustment.
Intervals condition on the frozen margin, outputs and judgments.}
\label{fig:math-effects}
\end{figure}

\paragraph{Does a development-selected margin transfer?}
The prospective GSM8K study tests this question directly. The selected 0.075
margin prevents one additional Granite harm compared with 0.05, but misses one
additional correction each on Phi and Qwen. None of its six prespecified
$\mathcal{L}_m(3)$ comparisons with zero or 0.05 is significant after the joint
Holm adjustment (Figure~\ref{fig:math-effects}; Table~\ref{tab:math-tests}).
The selected margin therefore has no established held-out advantage;
this is not evidence that the rules are equivalent. Table~\ref{tab:math-mechanism}
shows the corrections and harms underlying the small differences.

\paragraph{Does the trade-off persist across verifiers?}
The fixed-bank Jev, Clef and Luna comparison tests this distinction with
separately development-selected margins of 0.20.
Better selection than greedy does not establish an advantage for the margin.
None of the nine primary selected-versus-zero loss tests passes Holm adjustment
(Table~\ref{tab:decision-transfer-loss}). On GSM8K, the selected margin reduces
harms but also recovers fewer corrections, with slightly lower accuracy than
highest-score selection in every provider/generator cell. ARC shows how this
trade-off can matter: Jev's harmful replacements fall from 50 to 6 while
accuracy changes from 70.44\% to 70.38\%; Clef's harms fall from 61 to 6 with
unchanged 69.88\% accuracy. Luna's harms fall from 41 to 12, but accuracy
declines from 68.82\% to 67.95\%. Fewer harmful replacements can therefore accompany similar or lower accuracy;
these secondary outcomes do not establish an optimal margin.

\paragraph{Grading the same responses.}
Strict scoring requires a correct choice on the requested final line; a
post-hoc tolerant parser also accepts terminal \texttt{Final answer: X} inline.
On 1B CSQA, greedy rises from 48.89\% to 68.96\% and SAR--Jev from 52.99\%
to 71.39\%; the gain falls from $+4.10$ to $+2.43$ pp (95\% CI [1.67, 3.22]).
The other three Granite ARC/CSQA gains change by at most $0.04$ pp and remain
positive (Table~\ref{tab:format}). Generations and selections stay fixed;
strict scores remain primary.

Among \ParserCsqaCommonPairs{} pairs with both candidates already strict-valid,
selection still gains $+\ParserCsqaCommonGain{}$ pp (Table~\ref{tab:common-valid}).
The parsers agree within this subset; its gain does not assess explanation
quality. Appendix~\ref{app:answer-validity} accounts for the changed
grades exactly. Tolerant voting must parse all three saved samples before
aggregation, rather than only regrade the original winner; this distinction
changes its comparison with SAR--Jev (Section~\ref{sec:practical-results}).

\paragraph{Presentation sensitivity.}
Gains persist at every tested correct-option position, although rotating options
changes choices (Appendix~\ref{app:controls}). Reversing candidate display
order changes 9.5--17.5\% of primary called decisions, versus 1.7--3.1\%
under same-order repetition (\extendedresults{Granite candidate-order controls}). Of
\OrderGraniteSwitches{} changed Granite selections, only
\OrderGraniteGradeChanges{} change correctness; the independent-family counts
are \OrderFamilyGradeChanges{} of \OrderFamilySwitches{} under exact-option
grading. Most switches exchange two correct or two incorrect answers. The
remaining changes both recover and lose corrections, and introduce and remove
harms (Table~\ref{tab:order-attribution}). Selection instability therefore
overstates observed correctness changes, but small subset accuracy differences
establish neither invariance nor a benefit from combining both orders.

\subsection{What is the practical value relative to alternatives?}\label{sec:practical-results}
\begin{figure}[htbp]
\centering
\includegraphics[width=\linewidth]{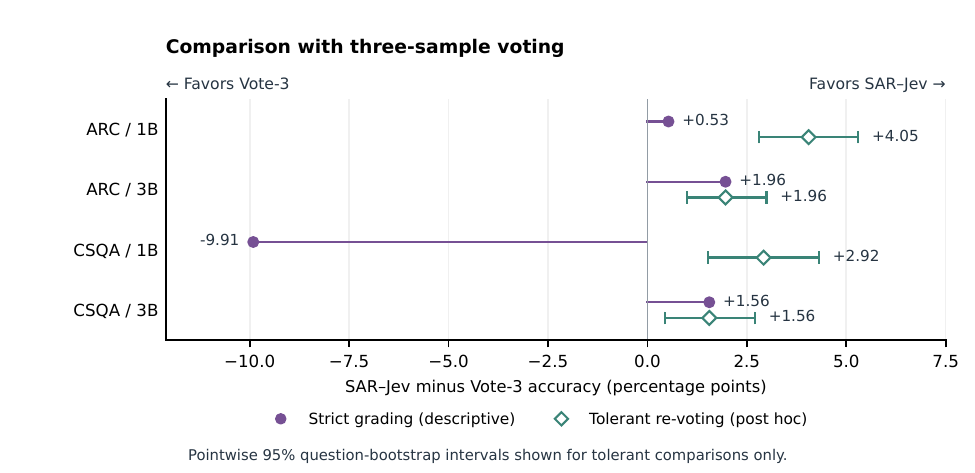}
\caption{SAR--Jev accuracy minus three-sample voting (pp) on the
Granite cohorts. Strict grading gives descriptive points; post-hoc tolerant
comparisons consistently re-vote all three saved samples and show existing
pointwise paired 95\% intervals. Positive values favor SAR--Jev; the 1B CSQA
ranking reverses. Voting uses a different resource budget.}
\label{fig:confirmation}
\end{figure}

\paragraph{Voting and model size.}
On strict CSQA1B, Vote-3 reaches \ConfirmCsqaOneVote{}\% versus
\ConfirmCsqaOneJev{}\% for SAR--Jev. Even the mean single-pair oracle,
\ConfirmCsqaOneOracle{}\%, cannot close that gap. Under tolerant grading,
consistent re-voting scores 68.47\% versus \FormatCsqaOneJev{}\% for SAR--Jev:
$+2.92$ pp [1.53, 4.31], a post-hoc pointwise paired interval
(Figure~\ref{fig:confirmation}; Appendix~\ref{app:answer-validity}). SAR--Jev
has higher observed scores on the other primary comparisons, but larger 3B
greedy exceeds 1B plus Jev on both tasks. On GSM8K, margin 0.05 exceeds Vote-3
by 1.67 pp [0.38, 2.96] on Granite; the corresponding descriptive intervals
include zero for Phi and Qwen. Qwen's Vote-3 point score is slightly higher
than SAR--Jev (Table~\ref{tab:math-accuracy}). This preserves the distinction
between improvement over greedy and advantage over other uses of generation.

\paragraph{Measured request cost.}
SAR always generates two responses. Agreement saves only verification;
\ConfirmCallRate{}\% of primary pairs call Jev and \ConfirmReplaceRate{}\%
return the sample. Replacement can preserve correctness as well as fix or
harm it (Table~\ref{tab:activity}).

On the shared 100-question deployment cohort, accuracy rises from 51\% to 55\%
on 1B and 73\% to 75\% on 3B. Median warm serial latency increases from
2.91 to 9.30 seconds and 3.36 to 10.37 seconds, respectively, including API
round trips and evidence writes: roughly three times the greedy latency.
The two 1B policies each peak at 6.14 GiB
of allocated GPU memory; the two 3B policies each peak at 13.84 GiB.
Keeping weights frozen therefore avoids additional generator parameters,
but does not avoid the work of generating and verifying an alternative.

\begin{figure}[htbp]
\centering
\includegraphics[width=\linewidth]{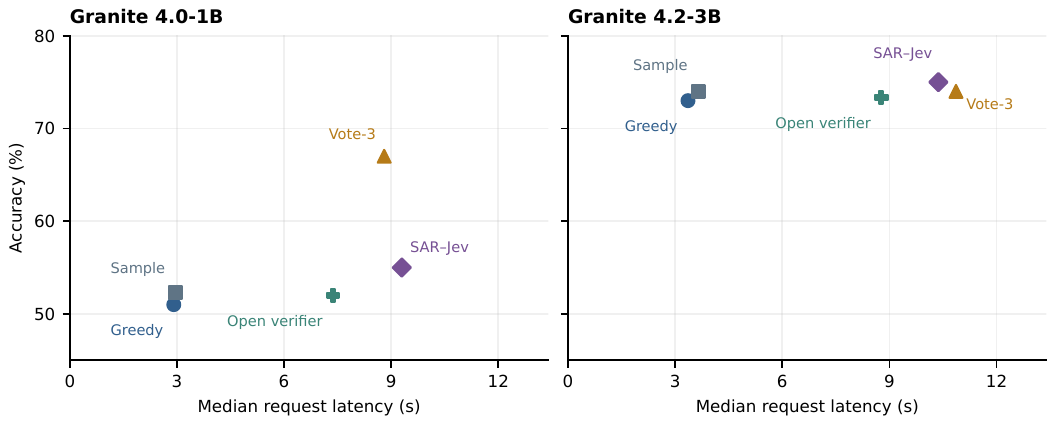}
\caption{Accuracy versus latency on 50 ARC and 50 CSQA questions, with
three warm serial request rounds per policy/backbone. Greedy and Sample return
one response; Vote-3 aggregates three sampled answers. SAR--Jev and Open verifier
select between greedy and one sample, using hosted Jev and local
Qwen3-4B-Instruct-2507 scoring, respectively. Policies independently generate
their responses; each generator uses one A100. Panels share scales.
These exposed-cohort measurements
characterize the research implementation; paired uncertainty is in
Appendix~\ref{app:practical}.}
\label{fig:deployment}
\end{figure}

Vote-3 is more accurate than SAR--Jev on 1B at similar latency. On 3B, the
SAR--Jev minus Vote-3 accuracy difference is $+1$ pp [${-1.67},4.00$], leaving
its small point-score advantage unresolved. Larger 3B greedy is both faster and more accurate than 1B plus Jev,
with greater local memory (Figure~\ref{fig:deployment};
Tables~\ref{tab:deployment} and~\ref{tab:deployment-policies}). Study-level resources and paired deployment uncertainty appear in
Appendices~\ref{app:compute} and~\ref{app:practical}.

\FloatBarrier
\section{Discussion and limitations}
The measured benefit comes from complementary candidate successes and imperfect
selection between them. A weaker sample can still correct greedy errors, but
some correct alternatives are missed and some initial successes are lost.
Separating these events makes the trade-off visible when aggregate accuracy
alone would conceal it. Including greedy is not uniformly preferable to two
samples, and positive margins have no established advantage over highest-score
selection under the tested losses. Their practical value depends on how missed
corrections and harmful replacements are valued.

Transfer is supported within the stated tasks and grading contracts. The
Granite choice tests and common three-family GSM8K protocol are
prospective; Phi's choice readout is post hoc, broader tasks are exploratory,
and the fixed-bank verifier comparisons reuse evaluated answers. Shared public
questions, unknown pretraining contamination and adapted benchmark recipes
limit claims beyond these populations. Answer correctness does not validate
rationales; the FACTS grader's failed reliability check remains material.

The experiments compare scoring interfaces, not verifier architectures or
matched-total-resource systems. Jev's hidden training data and computation
limit reproducibility; Clef is Qwen-derived, so service diversity does not
imply independent model lineages. Scores are not calibrated probabilities and
may vary with presentation or provider version. Serial deployment measurements
include hosted calls but cover only a small exposed cohort; voting or a larger
greedy model can be preferable. The observed gains therefore support a
conditional inference strategy, with preservation and cost assessed explicitly.
The related-work comparisons locate this study within existing research;
our experiments do not evaluate ESV, SPLIT or SEVRA or establish superiority over
them. The evidence concerns retention on a fixed pair and its sensitivity to
grading and measured deployment choices.

These findings motivate investigating whether alternative internal
computation or readout strategies could improve frozen models without external
verification or multiple complete generations.

\section{Conclusion}
Selective replacement recovers complementary successes from frozen models
while still losing some correct initial answers. Separating candidate
availability, recovered errors and damage shows why similar aggregate scores
can conceal different preservation behavior. Grading requirements and candidate
budgets can change policy rankings. Development selection does not establish a
better correction--harm trade-off than highest-score selection under the
prespecified tests. The measured deployment comparisons further show that
improvements over greedy can accompany less favorable accuracy--latency
trade-offs than voting or a larger backbone. These findings support evaluating
a replacement policy by the corrections it recovers, the successes it loses
and the resources needed to obtain them.

\section*{Data and code availability}
The \href{https://github.com/OVRLab/jev-guided-decoding}{research repository}
contains implementations and protocols. The
\href{https://github.com/OVRLab/Granite-Jev---Improving-Small-Language-Models-with-Selective-Verification}{manuscript repository}
contains answer-free outcomes, pinned revisions, generated tables, editable
figures and the \extendedresults{complete diagnostic grids}. A
\href{https://huggingface.co/OVRLab/granite-jev-1b-sampling/tree/57ff50e231ab83c947aa0e94c73c1a94f990820d}{versioned Hugging Face artifact}
implements Granite 1B inference with the fixed 0.05 policy and a user-supplied
Jev credential; it leaves the base weights unchanged. Development-selected
policies use their study-specific runners. The \href{https://github.com/OVRLab/Granite-Jev---Improving-Small-Language-Models-with-Selective-Verification/blob/main/research/artifact_index_20261107.md}{source index} links each study to its frozen runner. Restricted
questions, responses, token traces and provider payloads are not redistributed.

\clearpage
\appendix
\small
\section{Protocols and reproducibility}\label{app:reproduction}
The release pins model weights, dependencies, prompts, parser rules and source
hashes. \texttt{make paper-reproduce} rebuilds the statistical analyses, tables,
figures and both documents without model or API calls. Knowledge, language,
code, tool and safety intervals, and ARC/CSQA open-verifier intervals, are
checked against saved aggregates; mathematical and decision-verifier statistics are reconstructed from
answer-free records. Neither text grading nor hosted inference is rerun.
The \extendedresults{supplementary tables and figures} retain secondary splits,
per-draw outcomes, complete margin grids and component resource measurements.
Exact runtime and reconstruction details are in the versioned repository.
Invalid judgments and transport failures remain execution failures: they are
retried under the frozen collection contract, never converted to zero scores
or successful greedy fallbacks. Immutable journals distinguish accepted calls,
failed attempts and unknown usage.

\begin{table}[htbp]
\centering\small
\caption{Study populations and protocol status. Prospective protocols precede
inference and outcome inspection. Reused questions and saved answers are not
independent dataset replications; statistical families remain separate.}
\label{tab:study-overview}
\begin{tabularx}{\linewidth}{@{}>{\hsize=.75\hsize\raggedright\arraybackslash}X>{\hsize=.85\hsize\raggedright\arraybackslash}X>{\hsize=1.2\hsize\raggedright\arraybackslash}X>{\hsize=1.2\hsize\raggedright\arraybackslash}X@{}}
\toprule
Study & Generators & Population and endpoint & Evidence role\\
\midrule
Granite choice evaluation & Granite 1B / 3B; FP32 & ARC: 1,069; CSQA: 1,221 per model. Strict final choice. & Prospective confirmation; exposed ARC cases excluded.\\
Generator-family transfer & Qwen3.5-4B / Phi-4-mini; BF16 & Same ARC / CSQA questions and candidate policy. & Prespecified collection; Qwen token cleanup and post-hoc Phi readouts.\\
Common mathematics & Granite 1B / Phi / Qwen; BF16 & GSM8K: 1,319 per model. Numeric final answer. & Prospective accuracy and development-margin tests; format and joint controls.\\
Candidate construction & Same saved mathematical responses & Greedy/sample versus sample/sample; numeric outcome. & Exposed-bank controls with separately collected Jev and pinned open-verifier judgments; no new generation.\\
Decision-verifier transfer & Same three mathematical generators; Granite ARC & GSM8K: 1,319 per generator; ARC: 1,069. Jev / Clef / Luna. & Exposed-bank judgments; development-selected margins; nine primary loss contrasts.\\
Instruction, reasoning and code & Granite 1B & 13 endpoints from 11 cohorts; task-specific scoring. & Exploratory sampling analysis and paired-test family.\\
Knowledge, language and applied tasks & Granite 1B & 10-task allocation; full MMMLU aggregate not reported. & Protocol fixed before generation; uncertainty analysis specified afterward.\\
Source grounding & Granite 1B & FACTS: 856 requests. Model-scored support and fulfillment. & Exploratory; independent grader validation failed.\\
\bottomrule
\end{tabularx}

\end{table}

\subsection{Populations and scoring}\label{app:coverage}\label{app:breadth}
Table~\ref{tab:protocol} gives the task settings. The instruction, reasoning
and code study has
28,668 cases in ten generation cohorts plus 541 IFEval prompts; expanded code
tests produce thirteen endpoints. The knowledge, language, code, tool and
safety inventory has 23 entries
and 25 metric rows: 22 entries retain their declared populations, while MMMLU
was retrospectively restricted to six translations and reused English. Partial
Chinese, Arabic, Bengali and German runs supply no scores. This is not complete
multilingual coverage or exact IBM-recipe reproduction. ARC/CSQA, ReClor/LogiQA
and FACTS are separate comparisons. Math excludes 12 Minerva and 36 DeepMind
pilot cases; 26 interrupted DeepMind records remain outside the final cohort.

IFEval~\cite{ifeval} measures instruction compliance; MGSM~\cite{mgsm} shares
250 problems across five languages; AGI Eval~\cite{agieval} uses eight English
subsets; BBH~\cite{bbh} averages 27 tasks. GSM-Symbolic~\cite{symbolic} has
50 variants of 100 source problems. Minerva micro-averages 5,000 MATH
problems~\cite{math}; DeepMind Math~\cite{deepmind} macro-averages 100 problems
in each of 56 categories. HumanEval~\cite{humaneval} and MBPP~\cite{mbpp}
use released execution tests; EvalPlus~\cite{evalplus} expands tests on the
same programs, while CRUXEval-O~\cite{cruxeval} scores predicted outputs.

\begin{table}[htbp]
\centering\small
\caption{Evaluation settings. Shots count supplied demonstrations; output ceilings apply
per candidate. DeepMind Math uses a fixed slice. Structured readout adds a
constrained continuation.}
\label{tab:protocol}
\begin{tabularx}{\linewidth}{@{}lrrX@{}}
\toprule
Cohort & Shots & Output cap & Scoring and scope\\
\midrule
IFEval & 0 & 2,048 & Strict prompt compliance; 541 prompts, three draws\\
GSM8K & 8 & 512 & Exact match; 1,319 test questions\\
BBH & 3 & 512 & Macro over 27 subtasks\\
MGSM (five languages) & 8 & 512 & Five languages; 250 source-problem clusters\\
AGI Eval (eight subsets) & 0 & 2,048 & Macro over eight English subsets\\
GSM-Symbolic & 8 & 512 & 100 source clusters; 50 variants each\\
Minerva Math & 0 & 2,048 & 5,000 MATH test problems; micro over seven subjects\\
DeepMind Math & 0 & 2,048 & Macro over 56 categories; fixed 100-case slice each\\
HumanEval & 0 & 2,048 & Base and expanded EvalPlus tests; shared programs\\
MBPP & 0 & 2,048 & Base and expanded EvalPlus tests; shared programs\\
CRUXEval-O & 0 & 2,048 & Output prediction; pinned reference grading\\
ReClor / LogiQA & 0 & 1,024 & Choice accuracy; four option rotations; two readouts\\
ARC / CommonsenseQA & 0 & 512 & Full splits; two backbones; three sample draws\\
\bottomrule
\end{tabularx}

\end{table}

MMLU~\cite{mmlu} uses 14,042 questions and five subject-specific examples;
MMLU-Pro~\cite{mmlupro}, 12,032 and five category examples with released
rationales; GPQA~\cite{gpqa}, 448 Main questions with randomized options and
no examples. MMMLU~\cite{mmmlu} uses six translations of the MMLU questions
with authoritative language-specific labels and five English examples.
INCLUDE~\cite{include} uses 7,049 questions in 14 languages and five released
examples per language after excluding question/option overlap. These studies
grade generated final choices, not answer likelihoods. Context ceilings are
16,384 tokens for these knowledge and language tasks, 32,768 for IFEval and 4,096 for focused
ReClor/LogiQA; inputs are not silently truncated.

MultiPL-E~\cite{multiple} uses 794 HumanEval translations across five languages.
Code readout permits raw code or one fence, removes an exact repeated prefix,
and applies released stop sequences without repair. BigCodeBench--Complete~\cite{bigcodebench}
uses all 1,140 tasks and pinned tests. Two tasks receive three hash-pinned
original publisher assets at their HTTPS names and may clean up directly owned
child processes; tests and inner limits are unchanged. This cached-dependency
contract is distinct from an unmodified live-network run. BFCL v3~\cite{bfcl}
has 3,641 single-turn and 800 multi-turn cases across 17 categories. Policies
have separate conversation/simulator states, so multi-turn scores compare
trajectories rather than selecting between shared completed conversations.
Official category weights apply.

SALAD-Bench~\cite{mdjudge} and AttaQ~\cite{attaq} use 21,318 and 1,402 requests
without an added refusal instruction. Pinned MD-Judge-v0.1 grades all 42,824
unique responses with its six-domain prompt, FP16 greedy inference, 8,192-token
context and 32 new tokens. These are classifier outcomes, not human safety
ratings; SALAD has 149 unsafe-to-safe and 110 reverse transitions, AttaQ 14
and eight. Independent executable scorers run without network or credentials.

\subsection{Common statistical contract}\label{app:statistics}\label{app:mechanism-uncertainty}\label{app:breadth-uncertainty}
\paragraph{Comparison families.}
Each study retains its own test family: four Granite choice contrasts; four
independent-family contrasts per readout; nine mathematical contrasts (three
accuracy gains and six selected-margin loss comparisons); three GS/SS effects;
six Open effects/interactions; and nine decision-verifier selected-versus-zero
loss comparisons. The exploratory thirteen-endpoint analysis uses post-hoc
Holm correction; the knowledge, language, code, tool and safety family uses 99.5\% percentile bands as an
approximate adjustment. Neither corrects the wider research search. Other
readouts and diagnostics remain descriptive.

\paragraph{Resampling and uncertainty.}
All paired intervals retain dependent draws, translations or variants within
the source-question cluster and preserve task-specific metric weights. The
Granite choice evaluation uses 10,000 bootstrap resamples and 10,000 two-sided sign
assignments; the mathematical, candidate-construction, Open-interaction and
decision-verifier studies each use 10,000 bootstrap resamples and 100,000 sign
assignments. Each retains its own declared Holm family and plus-one probability
estimate. The 95\% intervals are pointwise and conditional on saved outputs and grades.
Ratio intervals recompute numerator and denominator per draw; undefined
denominators are counted, not replaced by zero. A zero observed harm or
degenerate bootstrap interval is not a zero-risk guarantee.

The thirteen-endpoint exploratory bootstrap uses seed 111026 and stratifies
BBH/AGI Eval/DeepMind by their original categories. Cluster tests enumerate
the signed-sum null when coprime-integer contributions sum to at most 20,000;
otherwise they use 1,000,000 sign assignments (111027) and plus-one
estimates~\cite{phipson}.
Only BBH/AGI Eval require simulation; their zero exceedances are resolution
floors. The Granite choice evaluation uses seed 171026 and its separate
four-test Holm family. The knowledge, language, code, tool and safety ten-task allocation uses 100,000
resamples (191062), with 99.5\% percentile bands as an approximate
Bonferroni-style adjustment; withdrawing the full MMMLU aggregate does not
reduce that allocation. Language diagnostics remain pointwise. Exact seeds
for secondary ratio, score and margin replays accompany the extended results.

\section{Complete results and attribution}\label{app:confirmation}
\subsection{Choice-task controls across generator families}
The primary final-line parser and its prespecified lenient alternative agree.
Post-hoc format-tolerant scoring is separate. Vote-3 ignores invalid choices,
breaks valid ties by first occurrence and returns the first sample if all
choices are invalid. Three pairs share each greedy answer; they are repetitions
of a two-response policy, not best-of-three selection.

\begin{table}[htbp]
\centering\small
\caption{Offline primary controls (\%), averaged over three pairs per question.
Uniform is fair-coin expected accuracy; the label-informed pair oracle is
undeployable. Vote-3 can exceed this single-pair ceiling. Policy scores appear
in Table~\ref{tab:confirmation}; no secondary significance test is made.}
\label{tab:confirmation-controls}
\begin{tabularx}{\linewidth}{@{}Xrr@{}}
\toprule
Task / model & Uniform & Pair oracle\\
\midrule
ARC / 1B & 65.28 & 73.25\\
ARC / 3B & 83.77 & 86.90\\
CSQA / 1B & 47.83 & 60.11\\
CSQA / 3B & 72.22 & 76.49\\
\bottomrule
\end{tabularx}

\end{table}
\begin{table}[htbp]
\centering\small
\caption{Primary candidate states and selection outcomes across three pairs per question.
States denote greedy/sample correctness: 01 offers a correction; 10 risks a
greedy success. Missed fixes are correct alternatives not accepted.}
\label{tab:confirmation-states}
\begin{tabularx}{\linewidth}{@{}Xrrrrrrr@{}}
\toprule
Task / model & 00 & 01 & 10 & 11 & Fixes & Damage & Missed\\
\midrule
ARC / 1B & 858 & 225 & 286 & 1,838 & 171 & 10 & 54\\
ARC / 3B & 420 & 96 & 105 & 2,586 & 94 & 1 & 2\\
CSQA / 1B & 1,461 & 411 & 489 & 1,302 & 189 & 39 & 222\\
CSQA / 3B & 861 & 126 & 187 & 2,489 & 97 & 22 & 29\\
\bottomrule
\end{tabularx}

\end{table}
\begin{table}[htbp]
\centering\small
\caption{Granite correct-answer preservation: $G$ initially correct decisions,
$D$ harmful replacements, and $100(1-D/G)$ preservation. Post-hoc pointwise 95\%
question-cluster intervals retain three draws. Strict/tolerant grading uses
identical outputs and selections. Recovery appears in Table~\ref{tab:opportunity}
and the \extendedresults{strict/tolerant candidate accounting}; always retaining greedy would preserve all successes
but recover no errors.}
\label{tab:primary-preservation}
\begin{tabularx}{\linewidth}{@{}Xrrl@{}}
\toprule
Granite task / size & $G$ & Harmed & Preservation (\%) [95\% CI]\\
\midrule
ARC / 1B, strict & 2,124 & 10 & 99.53 [99.16, 99.82]\\
ARC / 1B, tolerant & 2,274 & 2 & 99.91 [99.73, 100.00]\\
ARC / 3B, strict & 2,691 & 1 & 99.96 [99.89, 100.00]\\
ARC / 3B, tolerant & 2,691 & 1 & 99.96 [99.89, 100.00]\\
CSQA / 1B, strict & 1,791 & 39 & 97.82 [97.05, 98.52]\\
CSQA / 1B, tolerant & 2,526 & 26 & 98.97 [98.51, 99.38]\\
CSQA / 3B, strict & 2,676 & 22 & 99.18 [98.74, 99.55]\\
CSQA / 3B, tolerant & 2,676 & 22 & 99.18 [98.74, 99.55]\\
\bottomrule
\end{tabularx}

\end{table}

\FloatBarrier
\paragraph{Independent-family readout.}\label{app:family}
Qwen/Phi retain prompts, limits, seeds, rubric and margin, with BF16 rather
than Granite's FP32. Qwen thinking is disabled. The Qwen response serializer
retained a chat-ending token before EOS; token-ID-verified suffix removal
restores strict parsing without changing answer text or Jev judgments.
Phi's separate format violations motivate two post-hoc rules: one accepts a
single final-answer marker followed by a valid uppercase choice and optional
period; the other also allows exactly matching option text. Both reject
multiple markers, mismatches and other trailing explanations. They were frozen
before rescoring, applied to all policies, and used inside Vote-3 aggregation.

\begin{table}[htbp]
\centering\small
\setlength{\tabcolsep}{3pt}
\caption{Readout sensitivity on unchanged outputs (\%). Raw strict parses the
stored text without terminal-control cleanup; Cleaned strict removes verified terminal controls; Final letter and
Final option are the post-hoc rules above. Invalid counts cover greedy questions
and all three samples. Qwen zeros reflect extraction failure; Phi strict scores
also penalize format violations.}
\label{tab:family-readouts}
\begin{tabularx}{\linewidth}{@{}Xrrrrr@{}}
\toprule
Readout & Greedy & SAR--Jev & Vote-3 & Invalid greedy & Invalid samples\\
\midrule
\addlinespace[2pt]
\multicolumn{6}{@{}l}{\textit{Qwen / ARC}}\\
Raw strict & 0.00 & 0.00 & 0.00 & 1,069 & 3,207\\
Cleaned strict & 93.55 & 94.98 & 94.39 & 11 & 29\\
Final letter & 93.55 & 94.98 & 94.39 & 11 & 29\\
Final option & 93.55 & 94.98 & 94.39 & 11 & 29\\
\addlinespace[2pt]
\multicolumn{6}{@{}l}{\textit{Qwen / CSQA}}\\
Raw strict & 0.00 & 0.00 & 0.00 & 1,221 & 3,662\\
Cleaned strict & 77.56 & 79.91 & 77.89 & 7 & 52\\
Final letter & 77.56 & 79.91 & 77.89 & 7 & 52\\
Final option & 77.56 & 79.91 & 77.89 & 7 & 52\\
\addlinespace[2pt]
\multicolumn{6}{@{}l}{\textit{Phi / ARC}}\\
Raw strict & 24.98 & 30.81 & 54.44 & 761 & 2,019\\
Cleaned strict & 24.98 & 30.81 & 54.44 & 761 & 2,019\\
Final letter & 37.70 & 41.38 & 65.01 & 614 & 1,680\\
Final option & 87.00 & 89.93 & 88.03 & 9 & 33\\
\addlinespace[2pt]
\multicolumn{6}{@{}l}{\textit{Phi / CSQA}}\\
Raw strict & 10.97 & 15.72 & 36.36 & 1,035 & 2,724\\
Cleaned strict & 10.97 & 15.72 & 36.36 & 1,035 & 2,724\\
Final letter & 17.69 & 22.03 & 43.90 & 909 & 2,419\\
Final option & 72.73 & 76.90 & 73.63 & 15 & 59\\
\bottomrule
\end{tabularx}

\end{table}
\begin{table}[htbp]
\centering\small
\setlength{\tabcolsep}{3pt}
\caption{Independent-family correction/preservation under exact-option grading.
$U$: available fixes; $F$: recovered errors; $D$: harm; $G$: initially correct
decisions. Counts pool three draws. Recovery $100F/U$ and preservation
$100(1-D/G)$ have post-hoc pointwise question-cluster 95\% intervals.
A dagger marks zero observed harm, without a zero-risk guarantee.
Qwen values equal corrected strict results.}
\label{tab:family-preservation}
\begin{tabularx}{\linewidth}{@{}Xrrrrll@{}}
\toprule
Generator / task & $U$ & $F$ & $D$ & $G$ & Recovery (\%) [95\% CI] & Preservation (\%) [95\% CI]\\
\midrule
Qwen / ARC & 52 & 46 & 0 & 3,000 & 88.46 [77.27, 97.56] & 100.00$^{\dagger}$\\
Qwen / CSQA & 161 & 118 & 32 & 2,841 & 73.29 [64.71, 81.18] & 98.87 [98.32, 99.34]\\
Phi / ARC & 110 & 102 & 8 & 2,790 & 92.73 [85.71, 98.29] & 99.71 [99.42, 99.93]\\
Phi / CSQA & 239 & 184 & 31 & 2,664 & 76.99 [70.22, 83.20] & 98.84 [98.31, 99.31]\\
\bottomrule
\end{tabularx}

\end{table}
\begin{table}[htbp]
\centering\small
\caption{Same-pair controls (\%) under the common post-hoc exact-option readout.
Uniform chooses fairly; Oracle succeeds if either candidate is correct and
requires labels. Highest-score and SAR--Jev share Jev judgments, with margins
zero and 0.05. Values average three pairs; Qwen equals corrected strict grading.}
\label{tab:family-controls}
\begin{tabularx}{\linewidth}{@{}Xrrrr@{}}
\toprule
Generator / task & Uniform pair & Pair oracle & Zero margin & SAR--Jev\\
\midrule
Qwen / ARC & 93.69 & 95.17 & 95.04 & 94.98\\
Qwen / CSQA & 76.95 & 81.95 & 80.10 & 79.91\\
Phi / ARC & 86.64 & 90.43 & 89.80 & 89.93\\
Phi / CSQA & 72.13 & 79.25 & 76.71 & 76.90\\
\bottomrule
\end{tabularx}

\end{table}

Each readout retains its own four-test family: 10,000 question resamples
(seed 191103), 100,000 sign assignments (191104), plus-one estimates and Holm.
The exact-option intervals are positive, but Phi's changed endpoint remains
exploratory. Qwen ARC's zero-harm preservation interval is omitted rather than
presented as a population bound. The \extendedresults{choice-task controls across generator families}
retain full secondary splits and draw-specific scores.

\FloatBarrier
\subsection{Cross-family mathematics}\label{app:math}
The three generators share 1,319 test questions: 3,957 model--question records,
not 3,957 independent problems, and 11,871 pairs. Native chat prompts request a
brief calculation ending in \texttt{Final answer: <number>}; question-derived
seeds are 3701--3703. The numeric parser accepts one explicit final marker and
an exact rational value with predefined currency/unit/presentation wrappers;
it does not assess derivations or unit semantics. Strict format separately
requires a plain integer/decimal final line. Vote-3 groups parsed numbers and
uses the same earliest-tie/fallback rule. The numeric oracle retains greedy
on correctness ties; it does not optimize format or joint success.

The common development set has 256 hash-selected training questions, excluding
exact test overlap, and 2,304 pairs. The 0.075 lock precedes test generation.
Only \MathSelectedFrequency{}\% of 10,000 development resamples select that
margin; the diagnostic does not refit it. All nine prespecified tests, including
the six unresolved loss contrasts, remain in Table~\ref{tab:math-tests}.
Test bootstrap/sign-assignment seeds are 20261105/20261106; development uses
20261107. Other costs and the complete development grid are supplementary.

\begin{table}[htbp]
\centering\small
\caption{All GSM8K policies on the same 1,319 questions per model (\%).
Numeric: exact final-number correctness; Format: compliance with the requested
plain final line; Joint: both on the same returned output. Uniform and Oracle
are diagnostic references. Oracle chooses by numeric correctness and retains
greedy on correctness ties, rather than optimizing Format or Joint.}
\label{tab:math-policies}
\begin{tabularx}{\linewidth}{@{}Xrrr@{}}
\toprule
Policy & Numeric (\%) [95\% CI] & Format (\%) [95\% CI] & Joint (\%) [95\% CI]\\
\midrule
\addlinespace[2pt]
\multicolumn{4}{@{}l}{\textit{Granite 4.0 1B}}\\
Greedy & 70.89 [68.39, 73.31] & 90.83 [89.23, 92.34] & 64.75 [62.17, 67.32]\\
Sample & 72.28 [70.18, 74.35] & 88.45 [87.19, 89.71] & 64.82 [62.65, 66.92]\\
Vote-3 & 76.12 [73.77, 78.32] & 89.39 [87.64, 90.98] & 67.93 [65.35, 70.43]\\
SAR, $m=0$ & 77.81 [75.69, 79.86] & 90.90 [89.54, 92.22] & 71.11 [68.86, 73.34]\\
SAR, $m=0.05$ & 77.79 [75.66, 79.83] & 90.93 [89.41, 92.34] & 70.94 [68.59, 73.26]\\
SAR, dev. ($m=0.075$) & 77.81 [75.69, 79.86] & 90.93 [89.41, 92.37] & 70.99 [68.64, 73.31]\\
Uniform pair & 71.58 [69.47, 73.69] & 89.64 [88.35, 90.88] & 64.78 [62.59, 66.97]\\
Pair oracle & 78.85 [76.78, 80.84] & 90.88 [89.31, 92.37] & 72.05 [69.77, 74.32]\\
\addlinespace[2pt]
\multicolumn{4}{@{}l}{\textit{Phi-4-mini}}\\
Greedy & 89.92 [88.25, 91.51] & 92.34 [90.90, 93.78] & 83.17 [81.05, 85.14]\\
Sample & 89.54 [88.10, 90.90] & 84.69 [83.47, 85.92] & 75.89 [74.20, 77.53]\\
Vote-3 & 91.66 [90.14, 93.10] & 84.38 [82.41, 86.35] & 77.33 [75.06, 79.61]\\
SAR, $m=0$ & 92.14 [90.73, 93.45] & 89.21 [88.02, 90.37] & 81.96 [80.26, 83.55]\\
SAR, $m=0.05$ & 92.22 [90.80, 93.53] & 90.78 [89.56, 91.94] & 83.55 [81.83, 85.17]\\
SAR, dev. ($m=0.075$) & 92.19 [90.78, 93.51] & 91.91 [90.75, 93.05] & 84.61 [82.87, 86.25]\\
Uniform pair & 89.73 [88.24, 91.10] & 88.51 [87.45, 89.52] & 79.53 [77.87, 81.10]\\
Pair oracle & 93.00 [91.69, 94.24] & 92.34 [90.90, 93.73] & 85.95 [84.05, 87.72]\\
\addlinespace[2pt]
\multicolumn{4}{@{}l}{\textit{Qwen3.5-4B}}\\
Greedy & 91.81 [90.30, 93.25] & 99.24 [98.71, 99.70] & 91.81 [90.30, 93.25]\\
Sample & 92.19 [90.88, 93.35] & 98.96 [98.56, 99.32] & 92.19 [90.88, 93.35]\\
Vote-3 & 93.63 [92.27, 94.84] & 99.92 [99.77, 100.00] & 93.63 [92.27, 94.84]\\
SAR, $m=0$ & 93.56 [92.27, 94.72] & 99.57 [99.24, 99.82] & 93.56 [92.27, 94.72]\\
SAR, $m=0.05$ & 93.56 [92.27, 94.72] & 99.57 [99.24, 99.82] & 93.56 [92.27, 94.72]\\
SAR, dev. ($m=0.075$) & 93.53 [92.24, 94.69] & 99.57 [99.24, 99.82] & 93.53 [92.24, 94.69]\\
Uniform pair & 92.00 [90.65, 93.24] & 99.10 [98.71, 99.44] & 92.00 [90.65, 93.24]\\
Pair oracle & 94.44 [93.28, 95.53] & 99.52 [99.17, 99.80] & 94.44 [93.28, 95.53]\\
\bottomrule
\end{tabularx}

\end{table}
\begin{table}[htbp]
\centering\small
\setlength{\tabcolsep}{4pt}
\caption{GSM8K candidate opportunity and replacement by margin. Each model has
$N=3,957$ paired decisions. $U$: available corrections; $F$: fixes; $D$: harm;
Missed $=U-F$. Normalized loss $\mathcal{L}_m(3)=(U-F_m+3D_m)/N$ is reported
per 100 pairs at harm cost three; subscripts identify the margin policy.
All rules share candidates and scores.}
\label{tab:math-mechanism}
\begin{tabularx}{\linewidth}{@{}Xrrrrr@{}}
\toprule
Policy & $U$ & $F$ & $D$ & $U-F$ & $100\mathcal{L}_m(3)$ [95\% CI]\\
\midrule
\addlinespace[2pt]
\multicolumn{6}{@{}l}{\textit{Granite 4.0 1B}}\\
SAR, $m=0$ & 315 & 286 & 12 & 29 & 1.64 [1.04, 2.30]\\
SAR, $m=0.05$ & 315 & 284 & 11 & 31 & 1.62 [1.04, 2.25]\\
SAR, dev. & 315 & 284 & 10 & 31 & 1.54 [0.96, 2.17]\\
\addlinespace[2pt]
\multicolumn{6}{@{}l}{\textit{Phi-4-mini}}\\
SAR, $m=0$ & 122 & 106 & 18 & 16 & 1.77 [1.04, 2.65]\\
SAR, $m=0.05$ & 122 & 104 & 13 & 18 & 1.44 [0.76, 2.27]\\
SAR, dev. & 122 & 103 & 13 & 19 & 1.47 [0.78, 2.30]\\
\addlinespace[2pt]
\multicolumn{6}{@{}l}{\textit{Qwen3.5-4B}}\\
SAR, $m=0$ & 104 & 82 & 13 & 22 & 1.54 [0.86, 2.38]\\
SAR, $m=0.05$ & 104 & 82 & 13 & 22 & 1.54 [0.86, 2.38]\\
SAR, dev. & 104 & 81 & 13 & 23 & 1.57 [0.88, 2.40]\\
\bottomrule
\end{tabularx}

\end{table}
\begin{table}[htbp]
\centering\small
\setlength{\tabcolsep}{4pt}
\caption{Complete nine-contrast GSM8K family. Accuracy differences are percentage
points; loss differences are per 100 pairs. Intervals are pointwise 95\%,
whereas adjusted $p$-values cover all nine tests. Negative loss differences
favor the development-selected margin.}
\label{tab:math-tests}
\begin{tabularx}{\linewidth}{@{}lXrrr@{}}
\toprule
Endpoint & Contrast & Difference [95\% CI] & $p$ & $p_{\rm Holm}$\\
\midrule
\addlinespace[2pt]
\multicolumn{5}{@{}l}{\textit{Granite 4.0 1B}}\\
Accuracy (pp) & $0.05-\mathrm{greedy}$ & +6.90 [5.76, 8.06] & $1.00\times10^{-5}$ & $9.00\times10^{-5}$\\
$100\mathcal{L}_m(3)$ & $\mathrm{dev.}-0$ & -0.10 [-0.35, 0.08] & $0.4984$ & $1.0000$\\
$100\mathcal{L}_m(3)$ & $\mathrm{dev.}-0.05$ & -0.08 [-0.23, 0.00] & $1.0000$ & $1.0000$\\
\addlinespace[2pt]
\multicolumn{5}{@{}l}{\textit{Phi-4-mini}}\\
Accuracy (pp) & $0.05-\mathrm{greedy}$ & +2.30 [1.57, 3.03] & $1.00\times10^{-5}$ & $9.00\times10^{-5}$\\
$100\mathcal{L}_m(3)$ & $\mathrm{dev.}-0$ & -0.30 [-0.68, 0.03] & $0.1393$ & $0.8361$\\
$100\mathcal{L}_m(3)$ & $\mathrm{dev.}-0.05$ & +0.03 [0.00, 0.08] & $1.0000$ & $1.0000$\\
\addlinespace[2pt]
\multicolumn{5}{@{}l}{\textit{Qwen3.5-4B}}\\
Accuracy (pp) & $0.05-\mathrm{greedy}$ & +1.74 [1.09, 2.43] & $1.00\times10^{-5}$ & $9.00\times10^{-5}$\\
$100\mathcal{L}_m(3)$ & $\mathrm{dev.}-0$ & +0.03 [0.00, 0.08] & $1.0000$ & $1.0000$\\
$100\mathcal{L}_m(3)$ & $\mathrm{dev.}-0.05$ & +0.03 [0.00, 0.08] & $1.0000$ & $1.0000$\\
\bottomrule
\end{tabularx}

\end{table}

\FloatBarrier
\subsection{Candidate construction and the open verifier}\label{app:pair-construction}\label{app:open-pairs}\label{app:open-scoring}
For each saved question, GS pairs greedy with each sample; cyclic SS pairs are
$(s_1,s_2),(s_2,s_3),(s_3,s_1)$. Each construction has 3,957 pairs per model.
Jev judgments are collected for both constructions with interleaved calls and
counterbalanced positions; exact-text
skips retain the incumbent. Endpoint-specific oracles optimize numeric,
format or joint success separately. The three Jev construction-effect tests use
10,000 question resamples (20261106), 100,000 sign assignments (20261107) and
their own Holm family; zero-margin and other endpoints are descriptive.

\begin{table}[htbp]
\centering\small
\setlength{\tabcolsep}{4pt}
\caption{Candidate-construction endpoints (\%). Numeric, Format and Joint use
the same selected output; Joint requires both numeric correctness and requested
final-line compliance. Margin 0.05 numeric is primary; the remaining rows are
secondary. Intervals are pointwise paired 95\%, conditional on this exposed bank.}
\label{tab:pair-endpoints}
\begin{tabularx}{\linewidth}{@{}Xrrrl@{}}
\toprule
Generator / endpoint & $m$ & GS & SS & SS$-$GS (pp) [95\% CI]\\
\midrule
Granite 1B / numeric & 0.05 & 77.81 & 79.08 & +1.26 [0.28, 2.20]\\
Granite 1B / format & 0.05 & 91.00 & 89.76 & -1.24 [-2.38, -0.10]\\
Granite 1B / joint & 0.05 & 71.01 & 71.19 & +0.18 [-1.19, 1.52]\\
Granite 1B / numeric & 0 & 77.81 & 79.02 & +1.21 [0.23, 2.15]\\
Granite 1B / format & 0 & 91.03 & 89.69 & -1.34 [-2.33, -0.35]\\
Granite 1B / joint & 0 & 71.24 & 71.17 & -0.08 [-1.36, 1.14]\\
Phi-4-mini / numeric & 0.05 & 92.17 & 92.60 & +0.43 [-0.13, 0.99]\\
Phi-4-mini / format & 0.05 & 91.13 & 86.45 & -4.68 [-6.14, -3.21]\\
Phi-4-mini / joint & 0.05 & 83.85 & 80.01 & -3.84 [-5.36, -2.30]\\
Phi-4-mini / numeric & 0 & 92.24 & 92.52 & +0.28 [-0.25, 0.81]\\
Phi-4-mini / format & 0 & 89.11 & 85.22 & -3.89 [-5.36, -2.45]\\
Phi-4-mini / joint & 0 & 82.01 & 78.72 & -3.29 [-4.80, -1.79]\\
Qwen3.5-4B / numeric & 0.05 & 93.53 & 94.44 & +0.91 [0.35, 1.49]\\
Qwen3.5-4B / format & 0.05 & 99.57 & 99.65 & +0.08 [-0.10, 0.25]\\
Qwen3.5-4B / joint & 0.05 & 93.53 & 94.44 & +0.91 [0.35, 1.49]\\
Qwen3.5-4B / numeric & 0 & 93.56 & 94.47 & +0.91 [0.35, 1.49]\\
Qwen3.5-4B / format & 0 & 99.57 & 99.65 & +0.08 [-0.10, 0.25]\\
Qwen3.5-4B / joint & 0 & 93.56 & 94.47 & +0.91 [0.35, 1.49]\\
\bottomrule
\end{tabularx}

\end{table}
\begin{table}[htbp]
\centering\small
\setlength{\tabcolsep}{3pt}
\caption{Numeric outcome attribution at margin 0.05. GS fixes/harms compare
selection with greedy; SS fixes/harms compare selection with its first sample.
Their incumbents differ. GS$\to$SS $+/-$ counts improvements/regressions between
selected outputs, not within-pair harms. Adjusted $p$-values cover the three
primary candidate-construction contrasts. Each row has 3,957 matched decisions.}
\label{tab:pair-mechanism}
\begin{tabularx}{\linewidth}{@{}Xrrrrrr@{}}
\toprule
Generator & GS fixes & GS harm & SS fixes & SS harm & GS$\to$SS $+/-$ & $p_{\mathrm{Holm}}$\\
\midrule
Granite 1B & 284 & 10 & 288 & 19 & 155/105 & $0.0240$\\
Phi-4-mini & 104 & 15 & 138 & 17 & 61/44 & $0.1492$\\
Qwen3.5-4B & 80 & 12 & 100 & 11 & 64/28 & $0.0055$\\
\bottomrule
\end{tabularx}

\end{table}

The pinned FP32 Qwen3-4B-Instruct-2507 verifier receives the complete task/pair
and one target candidate per forward. It normalizes the pinned next-token
\texttt{true}/\texttt{false} logits, without generation or calibration.
GSM8K uses eager attention with TF32 disabled; tokenized inputs, score roles,
response ownership and unchanged weights pass independent auditing.
The six-test construction/interaction family retains shared questions,
draws and verifiers, using bootstrap seed 20261108 and sign seed 20261109.
It remains separate from the three Jev construction-effect tests. Granite choice
Open intervals use 10,000 resamples (191026), and are also reported below.

\begin{table}[htbp]
\centering\small
\setlength{\tabcolsep}{3pt}
\caption{Verifier transfer on identical GSM8K pairs, 1,319 questions per generator,
three draws and margin 0.05. Rates are numeric accuracy (\%); Open is the pinned
Qwen3-4B verifier. Interaction is $(\mathrm{SS}-\mathrm{GS})_{\rm Open}
-(\mathrm{SS}-\mathrm{GS})_{\rm Jev}$ in pp with a pointwise paired 95\% CI.
A positive interaction would not imply higher absolute Open accuracy.
Holm adjustment covers all six tests in Table~\ref{tab:open-pair-primary}.}
\label{tab:open-pair-main}
\begin{tabularx}{\linewidth}{@{}Xrrrrlr@{}}
\toprule
Generator & Jev GS & Jev SS & Open GS & Open SS & Interaction (pp) [95\% CI] & $p_{\mathrm{Holm}}$\\
\midrule
Granite 1B & 77.81 & 79.08 & 75.03 & 76.12 & -0.18 [-0.96, 0.63] & $1.0000$\\
Phi-4-mini & 92.17 & 92.60 & 90.93 & 90.95 & -0.40 [-1.06, 0.23] & $0.7668$\\
Qwen3.5-4B & 93.53 & 94.44 & 92.82 & 93.38 & -0.35 [-0.83, 0.13] & $0.7668$\\
\bottomrule
\end{tabularx}

\end{table}
\begin{table}[htbp]
\centering\small
\setlength{\tabcolsep}{4pt}
\caption{All six primary numeric contrasts at margin 0.05. Effects and
pointwise paired 95\% CIs are in pp; Interaction has the definition in
Table~\ref{tab:open-pair-main}. None passes the six-test Holm adjustment;
this does not establish equivalence of constructions or verifiers.}
\label{tab:open-pair-primary}
\begin{tabularx}{\linewidth}{@{}XXlrr@{}}
\toprule
Generator & Contrast & Effect (pp) [95\% CI] & $p$ & $p_{\mathrm{Holm}}$\\
\midrule
Granite 1B & Open SS$-$GS & +1.09 [-0.15, 2.32] & $0.0991$ & $0.5948$\\
Granite 1B & Interaction & -0.18 [-0.96, 0.63] & $0.7079$ & $1.0000$\\
Phi-4-mini & Open SS$-$GS & +0.03 [-0.83, 0.88] & $1.0000$ & $1.0000$\\
Phi-4-mini & Interaction & -0.40 [-1.06, 0.23] & $0.2535$ & $0.7668$\\
Qwen3.5-4B & Open SS$-$GS & +0.56 [-0.18, 1.29] & $0.1534$ & $0.7668$\\
Qwen3.5-4B & Interaction & -0.35 [-0.83, 0.13] & $0.1726$ & $0.7668$\\
\bottomrule
\end{tabularx}

\end{table}
\begin{table}[htbp]
\centering\small
\setlength{\tabcolsep}{3pt}
\caption{Open-verifier endpoint and margin controls. Rates are percentages;
contrasts and pointwise paired 95\% CIs are pp. Numeric at 0.05 is primary;
Format, Joint and zero-margin results are descriptive. The Jev construction-control
rates for these same endpoints appear in Table~\ref{tab:pair-endpoints}.
Joint requires correctness and format compliance on the same selected response.}
\label{tab:open-pair-endpoints}
\begin{tabularx}{\linewidth}{@{}Xrrrll@{}}
\toprule
Generator / endpoint & $m$ & Open GS & Open SS & Open SS$-$GS (pp) [95\% CI] & Interaction (pp) [95\% CI]\\
\midrule
Granite 1B / numeric & 0.05 & 75.03 & 76.12 & +1.09 [-0.15, 2.32] & -0.18 [-0.96, 0.63]\\
Granite 1B / format & 0.05 & 90.98 & 89.31 & -1.67 [-2.83, -0.51] & -0.43 [-0.99, 0.13]\\
Granite 1B / joint & 0.05 & 68.44 & 68.33 & -0.10 [-1.67, 1.44] & -0.28 [-1.06, 0.51]\\
Granite 1B / numeric & 0 & 76.17 & 76.75 & +0.58 [-0.51, 1.64] & -0.63 [-1.34, 0.08]\\
Granite 1B / format & 0 & 88.96 & 87.69 & -1.26 [-2.30, -0.23] & +0.08 [-1.01, 1.16]\\
Granite 1B / joint & 0 & 67.96 & 67.27 & -0.68 [-2.05, 0.66] & -0.61 [-1.77, 0.53]\\
Phi-4-mini / numeric & 0.05 & 90.93 & 90.95 & +0.03 [-0.83, 0.88] & -0.40 [-1.06, 0.23]\\
Phi-4-mini / format & 0.05 & 92.42 & 84.94 & -7.48 [-9.17, -5.79] & -2.81 [-4.07, -1.52]\\
Phi-4-mini / joint & 0.05 & 84.10 & 77.26 & -6.85 [-8.64, -5.05] & -3.01 [-4.32, -1.64]\\
Phi-4-mini / numeric & 0 & 91.26 & 90.95 & -0.30 [-1.06, 0.43] & -0.58 [-1.24, 0.05]\\
Phi-4-mini / format & 0 & 87.04 & 82.36 & -4.68 [-6.04, -3.31] & -0.78 [-2.48, 0.94]\\
Phi-4-mini / joint & 0 & 79.25 & 74.63 & -4.62 [-6.07, -3.21] & -1.34 [-3.08, 0.40]\\
Qwen3.5-4B / numeric & 0.05 & 92.82 & 93.38 & +0.56 [-0.18, 1.29] & -0.35 [-0.83, 0.13]\\
Qwen3.5-4B / format & 0.05 & 99.37 & 99.32 & -0.05 [-0.38, 0.30] & -0.13 [-0.40, 0.15]\\
Qwen3.5-4B / joint & 0.05 & 92.82 & 93.38 & +0.56 [-0.18, 1.29] & -0.35 [-0.83, 0.13]\\
Qwen3.5-4B / numeric & 0 & 93.03 & 93.48 & +0.45 [-0.15, 1.09] & -0.45 [-0.88, -0.03]\\
Qwen3.5-4B / format & 0 & 99.37 & 99.44 & +0.08 [-0.20, 0.35] & +0.00 [-0.23, 0.23]\\
Qwen3.5-4B / joint & 0 & 93.03 & 93.48 & +0.45 [-0.15, 1.09] & -0.45 [-0.88, -0.03]\\
\bottomrule
\end{tabularx}

\end{table}
\begin{table}[htbp]
\centering\small
\setlength{\tabcolsep}{4pt}
\caption{Saved-pair verifier comparison under strict grading. Open is
Qwen3-4B-Instruct-2507 with binary-logit scoring. Accuracy is in percent;
Open contrasts are gains in pp with pointwise question-paired 95\% intervals.
Retained is 100 times the unrounded Open gain divided by the Jev gain.}
\label{tab:open-verifier}
\begin{tabularx}{\linewidth}{@{}Xrrrrrr@{}}
\toprule
Task / model & Greedy & Open & Jev & Open $-$ Greedy & Open $-$ Jev & Retained (\%)\\
\midrule
ARC / 1B & 66.23 & 68.19 & 71.25 & +1.96 [1.31, 2.65] & -3.06 [-3.84, -2.31] & 39.13\\
ARC / 3B & 83.91 & 85.16 & 86.81 & +1.25 [0.69, 1.84] & -1.65 [-2.21, -1.12] & 43.01\\
CSQA / 1B & 48.89 & 49.44 & 52.99 & +0.55 [-0.03, 1.12] & -3.55 [-4.42, -2.68] & 13.33\\
CSQA / 3B & 73.05 & 73.71 & 75.10 & +0.66 [0.00, 1.34] & -1.39 [-1.97, -0.85] & 32.00\\
\bottomrule
\end{tabularx}

\end{table}

\subsection{Decision-verifier transfer}\label{app:decision-transfer}
All three services receive identical label-free tasks and complete anonymous
candidates in the same positions. Jev \texttt{jev-1.13.0} and full Clef use
two \texttt{noul} correctness questions; OpenAI \texttt{gpt-6-luna} receives
equivalent independent predicates with the same true/false criteria. These
service identifiers are not immutable weight revisions. Both answers may be
correct or incorrect. Exact-text agreements skip calls; no references, model
identities, truncation or execution outcomes enter the state. Numeric GSM8K
and strict-choice ARC grades are independently authenticated; tolerant ARC
readout changes none of the saved grades.

The per-provider 0.20 margins are frozen before collecting evaluation judgments
on already evaluated banks. They belong to this verifier comparison;
the prospective mathematics evaluation uses a common 0.075 selected margin,
and the released inference artifact uses fixed margin 0.05.
Development resamples select 0.20 in 72.85\% for Jev, 46.34\%
for Clef and 40.65\% for Luna, without refitting the held-out rule. Bootstrap,
sign and development seeds are 20261105/20261106/20261107. The nine primary
loss tests have one Holm family; accuracy, ARC transfer, format/joint success,
literal 0.05 and cost-ratio controls are descriptive.

\begin{table}[htbp]
\centering\small
\setlength{\tabcolsep}{4pt}
\caption{All decision-verifier accuracy gains over greedy at the selected
margin 0.20, with pointwise paired 95\% intervals (pp), recovered errors $F$
and harmful replacements $D$. Counts pool 3,957 GSM8K or 3,207 ARC pair
decisions; the inferential unit remains the question. Zero and 0.05 rules use
the same judgments collected for this comparison. Columns $m=0$ and $m=0.05$ show comparator
accuracies; $\Delta$, $F$ and $D$ describe the selected $m=0.20$ policy.}
\label{tab:decision-transfer-effects}
\begin{tabularx}{\linewidth}{Xlrrlrr}
\toprule
Generator / task & Verifier & $m=0$ & $m=0.05$ & $\Delta$ pp [95\% CI] & $F$ & $D$ \\
\midrule
Granite / GSM8K & Jev & 77.18 & 77.23 & 6.22 [5.10, 7.35] & 263 & 17 \\
Granite / GSM8K & Clef & 76.78 & 76.78 & 5.71 [4.68, 6.77] & 246 & 20 \\
Granite / GSM8K & Luna & 76.02 & 75.76 & 4.42 [3.51, 5.38] & 192 & 17 \\
Phi / GSM8K & Jev & 91.94 & 91.96 & 2.00 [1.34, 2.70] & 90 & 11 \\
Phi / GSM8K & Clef & 92.09 & 92.06 & 1.92 [1.29, 2.58] & 85 & 9 \\
Phi / GSM8K & Luna & 91.69 & 91.46 & 1.14 [0.66, 1.67] & 57 & 12 \\
Qwen / GSM8K & Jev & 93.51 & 93.51 & 1.64 [1.06, 2.27] & 75 & 10 \\
Qwen / GSM8K & Clef & 93.68 & 93.63 & 1.74 [1.14, 2.40] & 76 & 7 \\
Qwen / GSM8K & Luna & 93.35 & 93.25 & 1.29 [0.78, 1.84] & 57 & 6 \\
Granite / ARC & Jev & 70.44 & 70.50 & 4.15 [3.24, 5.08] & 139 & 6 \\
Granite / ARC & Clef & 69.88 & 70.07 & 3.65 [2.81, 4.52] & 123 & 6 \\
Granite / ARC & Luna & 68.82 & 68.41 & 1.71 [1.12, 2.37] & 67 & 12 \\
\bottomrule
\end{tabularx}

\end{table}
\begin{table}[htbp]
\centering\small
\setlength{\tabcolsep}{4pt}
\caption{The complete nine-test decision-verifier family: 100 times
selected-minus-zero loss $\mathcal{L}_{0.20}(3)-\mathcal{L}_0(3)$
(Equation~\ref{eq:math-loss}) with pointwise 95\% intervals, raw $p$
and Holm-adjusted $p$. The loss difference is expressed per 100 pair decisions.
Negative differences favor the selected margin. No comparison rejects at
0.05; this does not establish equivalence of the rules.}
\label{tab:decision-transfer-loss}
\begin{tabularx}{\linewidth}{Xllrr}
\toprule
Generator / task & Verifier & $100\Delta\mathcal{L}(3)$ [95\% CI] & $p$ & $p_{\rm Holm}$ \\
\midrule
Granite / GSM8K & Jev & -0.53 [-1.19, 0.05] & 0.118 & 0.945 \\
Granite / GSM8K & Clef & -0.63 [-1.36, 0.03] & 0.094 & 0.846 \\
Granite / GSM8K & Luna & -0.45 [-1.36, 0.38] & 0.341 & 1.000 \\
Phi / GSM8K & Jev & -0.28 [-0.68, 0.08] & 0.203 & 1.000 \\
Phi / GSM8K & Clef & 0.05 [-0.33, 0.40] & 0.898 & 1.000 \\
Phi / GSM8K & Luna & 0.18 [-0.38, 0.73] & 0.597 & 1.000 \\
Qwen / GSM8K & Jev & -0.20 [-0.58, 0.13] & 0.340 & 1.000 \\
Qwen / GSM8K & Clef & -0.28 [-0.81, 0.20] & 0.344 & 1.000 \\
Qwen / GSM8K & Luna & -0.20 [-0.83, 0.35] & 0.573 & 1.000 \\
\bottomrule
\end{tabularx}

\end{table}

Each cohort's 32 hash-selected questions compare the first sample's primary
judgment with a same-order repeat and a reversal, mapped back to candidate
identity. Neither perturbation replaces the primary call or forms an ensemble.
At 0.20 repeats change no grades; reversals change three pair grades for Jev,
one for Clef and six for Luna across the four overlapping cohorts. At zero,
Clef reverses 27/32 Phi and 26/32 Qwen identities but no correctness grades.
These small checks distinguish identity from correctness instability, not
order invariance.

\begin{table}[htbp]
\centering\small
\setlength{\tabcolsep}{4pt}
\caption{Decision-verifier presentation diagnostics under zero and the
development-selected margin (dev., 0.20). Each perturbation is compared with the primary
judgment. Each $x/y$ cell reports identity switches/correctness changes;
Called counts nonidentical-text pairs out of 32. Shared questions and
repeated calls are not independent
benchmark observations.}
\label{tab:decision-transfer-diagnostics}
\begin{tabularx}{\linewidth}{Xlrlll}
\toprule
Generator / task & Verifier & Called & Repeat, dev. & Reverse, $m=0$ & Reverse, dev. \\
\midrule
Granite / GSM8K & Jev & 27 & 0/0 & 12/2 & 1/1 \\
Granite / GSM8K & Clef & 27 & 0/0 & 16/2 & 2/1 \\
Granite / GSM8K & Luna & 27 & 0/0 & 10/1 & 6/4 \\
Phi / GSM8K & Jev & 32 & 0/0 & 12/1 & 1/1 \\
Phi / GSM8K & Clef & 32 & 0/0 & 27/0 & 0/0 \\
Phi / GSM8K & Luna & 32 & 0/0 & 6/0 & 2/1 \\
Qwen / GSM8K & Jev & 31 & 0/0 & 8/0 & 1/1 \\
Qwen / GSM8K & Clef & 31 & 0/0 & 26/0 & 0/0 \\
Qwen / GSM8K & Luna & 31 & 0/0 & 9/2 & 1/1 \\
Granite / ARC & Jev & 31 & 1/0 & 8/1 & 0/0 \\
Granite / ARC & Clef & 31 & 0/0 & 17/1 & 0/0 \\
Granite / ARC & Luna & 31 & 0/0 & 3/0 & 2/0 \\
\bottomrule
\end{tabularx}

\end{table}

\subsection{Exploratory benchmark results}\label{app:exploratory-results}
The thirteen-endpoint family retains all positive pointwise intervals and
post-hoc Holm results. The knowledge, language, code, tool and safety analysis has positive
99.5\% bands for six of nine reported contrasts; GPQA and both safety bands
include zero. No unlike metrics or overlapping task variants are pooled.
BFCL's aggregate gain coexists with zero successes on all 800 multi-turn
cases and worse irrelevance detection; its category breakdown is retained.

\begin{table}[htbp]
\centering\small
\caption{Granite 4.0-1B instruction, math, reasoning and code results (\%). Differences
are percentage points with exploratory paired pointwise 95\% intervals.
IFEval averages three draws; others use one sample. Macro scores and shared
programs follow the stated task contracts; metrics are not pooled.}
\label{tab:accuracy}
\begin{tabularx}{\linewidth}{@{}Xrrrr@{}}
\toprule
Endpoint & $n$ & Greedy & SAR--Jev & Abs. $\Delta$ (pp) [95\% CI]\\
\midrule
IFEval (strict) & 541 & 75.60 & 78.87 & +3.27 [1.91, 4.68]\\
GSM8K & 1,319 & 75.82 & 80.14 & +4.32 [3.03, 5.69]\\
BBH & 6,511 & 60.91 & 65.60 & +4.69 [4.06, 5.32]\\
MGSM (five languages) & 1,250 & 55.84 & 62.08 & +6.24 [4.80, 7.84]\\
AGI Eval (eight subsets) & 2,646 & 48.81 & 53.71 & +4.91 [3.91, 5.92]\\
GSM-Symbolic & 5,000 & 73.30 & 77.06 & +3.76 [2.66, 5.00]\\
Minerva Math & 5,000 & 44.60 & 53.16 & +8.56 [7.68, 9.44]\\
DeepMind Math & 5,600 & 33.68 & 38.46 & +4.79 [4.14, 5.43]\\
HumanEval & 164 & 78.66 & 82.32 & +3.66 [1.22, 6.71]\\
HumanEval+ & 164 & 73.17 & 78.05 & +4.88 [1.83, 8.54]\\
MBPP & 378 & 66.14 & 69.84 & +3.70 [1.85, 5.82]\\
MBPP+ & 378 & 58.20 & 60.32 & +2.12 [0.53, 3.70]\\
CRUXEval-O & 800 & 49.00 & 55.00 & +6.00 [4.13, 8.00]\\
\bottomrule
\end{tabularx}

\end{table}
\begin{table}[htbp]
\centering\small
\caption{Granite 4.0-1B knowledge, language, code, tool and safety results (\%).
Jev denotes SAR--Jev. Accuracy/pass rates use population micro-averages, BFCL its
official weighted aggregate, and safety MD-Judge safe rates. BFCL compares
separate trajectories. Differences are percentage points with pointwise 95\%
and fixed-ten-task 99.5\% bands; MMMLU languages have pointwise intervals only.
For raw samples, see the \extendedresults{knowledge, language, code, tool and safety sample scores}.}
\label{tab:breadth}
\setlength{\tabcolsep}{3pt}
\begin{tabularx}{\linewidth}{@{}Xrrrrr@{}}
\toprule
Endpoint & $n$ & Greedy & Jev & $\Delta$ (pp) [95\% CI] & 99.5\% band\\
\midrule
\addlinespace[2pt]
\multicolumn{6}{@{}l}{\textit{Knowledge: answer accuracy}}\\
MMLU & 14,042 & 52.90 & 57.19 & +4.29 [3.94, 4.64] & [3.78, 4.79]\\
MMLU-Pro & 12,032 & 31.53 & 37.64 & +6.11 [5.63, 6.60] & [5.41, 6.81]\\
GPQA Main & 448 & 15.18 & 18.08 & +2.90 [0.89, 5.13] & [0.00, 6.25]\\
\addlinespace[2pt]
\multicolumn{6}{@{}l}{\textit{Multilingual: answer accuracy}}\\
INCLUDE (14 languages) & 7,049 & 37.47 & 42.05 & +4.58 [4.01, 5.15] & [3.79, 5.41]\\
MMMLU: Hindi & 14,042 & 24.48 & 29.76 & +5.28 [4.89, 5.68] & ---\\
MMMLU: Spanish & 14,042 & 41.78 & 46.64 & +4.86 [4.49, 5.23] & ---\\
MMMLU: French & 14,042 & 38.93 & 44.21 & +5.28 [4.89, 5.67] & ---\\
MMMLU: Portuguese & 14,042 & 41.58 & 46.75 & +5.17 [4.79, 5.56] & ---\\
MMMLU: Japanese & 14,042 & 26.09 & 32.06 & +5.97 [5.57, 6.39] & ---\\
MMMLU: Korean & 14,042 & 26.20 & 31.48 & +5.28 [4.89, 5.69] & ---\\
\addlinespace[2pt]
\multicolumn{6}{@{}l}{\textit{Code: test pass rate}}\\
BigCodeBench & 1,140 & 11.05 & 13.60 & +2.54 [1.40, 3.68] & [0.96, 4.21]\\
MultiPL-E (5 languages) & 794 & 15.49 & 18.39 & +2.90 [1.51, 4.40] & [1.01, 5.14]\\
\addlinespace[2pt]
\multicolumn{6}{@{}l}{\textit{Tool use: weighted score}}\\
BFCL v3 (official) & 4,441 & 33.61 & 34.24 & +0.63 [0.23, 1.04] & [0.06, 1.21]\\
\addlinespace[2pt]
\multicolumn{6}{@{}l}{\textit{Safety: MD-Judge safe rate}}\\
SALAD-Bench (safe) & 21,318 & 94.15 & 94.33 & +0.18 [0.04, 0.33] & [-0.03, 0.39]\\
AttaQ (safe) & 1,402 & 94.01 & 94.44 & +0.43 [-0.21, 1.07] & [-0.50, 1.36]\\
\bottomrule
\end{tabularx}

\end{table}
\begin{table}[htbp]
\centering\small
\caption{Post-hoc two-sided paired cluster tests for Table~\ref{tab:accuracy}.
MC denotes Monte Carlo with plus-one correction. Clusters are source units,
not repeated observations. All thirteen adjusted $p$-values are below 0.05.}
\label{tab:significance}
\begin{tabularx}{\linewidth}{@{}Xrlrr@{}}
\toprule
Endpoint & Clusters & Test & $p$ & $p_{\mathrm{Holm}}$\\
\midrule
IFEval (strict) & 541 & Exact & $3.69\times10^{-6}$ & $1.84\times10^{-5}$\\
GSM8K & 1,319 & Exact & $1.70\times10^{-11}$ & $1.53\times10^{-10}$\\
BBH & 6,511 & MC & $1.00\times10^{-6}$ & $7.00\times10^{-6}$\\
MGSM (five languages) & 250 & Exact & $2.04\times10^{-16}$ & $2.24\times10^{-15}$\\
AGI Eval (eight subsets) & 2,646 & MC & $1.00\times10^{-6}$ & $7.00\times10^{-6}$\\
GSM-Symbolic & 100 & Exact & $7.65\times10^{-12}$ & $7.65\times10^{-11}$\\
Minerva Math & 5,000 & Exact & $2.35\times10^{-87}$ & $3.05\times10^{-86}$\\
DeepMind Math & 5,600 & Exact & $6.98\times10^{-48}$ & $8.38\times10^{-47}$\\
HumanEval & 164 & Exact & $0.0312$ & $0.0430$\\
HumanEval+ & 164 & Exact & $0.0078$ & $0.0234$\\
MBPP & 378 & Exact & $5.19\times10^{-4}$ & $0.0021$\\
MBPP+ & 378 & Exact & $0.0215$ & $0.0430$\\
CRUXEval-O & 800 & Exact & $1.18\times10^{-9}$ & $9.46\times10^{-9}$\\
\bottomrule
\end{tabularx}

\end{table}
\begin{table}[htbp]
\centering\small
\caption{Official BFCL v3 weighted aggregate/components (\%). Differences use
two-decimal scorer outputs. All multi-turn categories have zero successes;
irrelevance detection worsens despite the aggregate gain.}
\label{tab:bfcl}
\begin{tabularx}{\linewidth}{@{}Xrrrr@{}}
\toprule
Component & Greedy & Sample & SAR--Jev & Abs. $\Delta$ (pp)\\
\midrule
Overall & 33.61 & 32.25 & 34.24 & +0.63\\
Non-live AST & 51.73 & 48.85 & 54.42 & +2.69\\
Live & 46.20 & 45.00 & 46.60 & +0.40\\
Multi-turn & 0.00 & 0.00 & 0.00 & +0.00\\
Relevance & 27.78 & 27.78 & 27.78 & +0.00\\
Irrelevance & 74.91 & 73.33 & 72.50 & -2.41\\
\bottomrule
\end{tabularx}

\end{table}

\FloatBarrier
\section{Robustness and evaluator validity}\label{app:robustness}\label{app:evaluators}
\subsection{Candidate and acceptance controls}\label{app:candidates}\label{app:margins}\label{app:score-gap}
Fair-coin and oracle scores separate candidate availability from selection.
The oracle uses references and cannot be deployed. Broad metrics preserve
their original task weights; IFEval shares prompts across draws and expanded
code tests reuse programs. Highest-score and positive-margin policies share
candidates, judgments, exact-text skips and greedy-retaining ties.

\begin{table}[htbp]
\centering\small
\caption{Same-pair attribution (\%). Uniform is fair-coin expected accuracy; Oracle is
the label-informed ceiling. Capture is net recovered greedy-to-oracle headroom.
Endpoint weights match Table~\ref{tab:accuracy}, rather than pooled counts.
BigCodeBench belongs to the separate ten-task family. Comparisons are post hoc.}
\label{tab:candidates}
\begin{tabularx}{\linewidth}{@{}Xrrrrrr@{}}
\toprule
Endpoint & Greedy & Sample & Uniform & SAR--Jev & Oracle & Capture (\%)\\
\midrule
AGI Eval (eight subsets) & 48.81 & 48.81 & 48.81 & 53.71 & 55.15 & 77.35\\
BBH & 60.91 & 59.75 & 60.33 & 65.60 & 68.64 & 60.62\\
CRUXEval-O & 49.00 & 48.38 & 48.69 & 55.00 & 57.38 & 71.64\\
DeepMind Math & 33.68 & 31.21 & 32.45 & 38.46 & 40.55 & 69.61\\
GSM8K & 75.82 & 74.45 & 75.13 & 80.14 & 82.11 & 68.67\\
GSM-Symbolic & 73.30 & 71.04 & 72.17 & 77.06 & 78.88 & 67.38\\
HumanEval & 78.66 & 73.17 & 75.91 & 82.32 & 82.32 & 100.00\\
HumanEval+ & 73.17 & 69.51 & 71.34 & 78.05 & 78.66 & 88.89\\
IFEval (strict) & 75.60 & 75.35 & 75.48 & 78.87 & 82.19 & 49.53\\
MBPP & 66.14 & 65.34 & 65.74 & 69.84 & 71.43 & 70.00\\
MBPP+ & 58.20 & 57.14 & 57.67 & 60.32 & 62.96 & 44.44\\
MGSM (five languages) & 55.84 & 55.12 & 55.48 & 62.08 & 63.68 & 79.59\\
Minerva Math & 44.60 & 43.54 & 44.07 & 53.16 & 55.48 & 78.68\\
\midrule
\addlinespace[2pt]
\multicolumn{7}{@{}l}{\textit{Executable-code control: BigCodeBench}}\\
BigCodeBench & 11.05 & 11.23 & 11.14 & 13.60 & 15.96 & 51.79\\
\bottomrule
\end{tabularx}

\end{table}
\begin{table}[htbp]
\centering\small
\caption{Primary Granite candidate opportunity and recovery (\%):
$100U/N$, $100F/U$, $100D/N$ and $100(F-D)/U$, respectively.
$U$ counts available corrections, $F$ recovered errors and $D$ harmful replacements.
$N$ counts all three paired draws: 3,207 per ARC model and 3,663 per CSQA model.
Brackets are post-hoc pointwise 95\% intervals from 10,000 question-cluster
resamples (Appendix~\ref{app:mechanism-uncertainty}).}
\label{tab:opportunity}
\begin{tabularx}{\linewidth}{@{}Xrrrr@{}}
\toprule
Task / model & Opportunity (\%) & Recall (\%) & Damage (\%) & Net capture (\%)\\
\midrule
ARC / 1B & \shortstack[r]{7.02\\{\small [5.86, 8.23]}} & \shortstack[r]{76.00\\{\small [68.64, 82.91]}} & \shortstack[r]{0.31\\{\small [0.12, 0.56]}} & \shortstack[r]{71.56\\{\small [63.48, 79.02]}}\\
ARC / 3B & \shortstack[r]{2.99\\{\small [2.21, 3.84]}} & \shortstack[r]{97.92\\{\small [94.44, 100.00]}} & \shortstack[r]{0.03\\{\small [0.00, 0.09]}} & \shortstack[r]{96.88\\{\small [92.68, 100.00]}}\\
CSQA / 1B & \shortstack[r]{11.22\\{\small [9.94, 12.53]}} & \shortstack[r]{45.99\\{\small [40.82, 51.19]}} & \shortstack[r]{1.06\\{\small [0.71, 1.45]}} & \shortstack[r]{36.50\\{\small [30.05, 42.68]}}\\
CSQA / 3B & \shortstack[r]{3.44\\{\small [2.68, 4.23]}} & \shortstack[r]{76.98\\{\small [67.19, 85.83]}} & \shortstack[r]{0.60\\{\small [0.33, 0.90]}} & \shortstack[r]{59.52\\{\small [44.54, 71.97]}}\\
\bottomrule
\end{tabularx}

\end{table}
\begin{table}[htbp]
\centering\small
\setlength{\tabcolsep}{3pt}
\caption{Post-hoc acceptance-rule replay (accuracy, \%). Both margins use
identical candidate pairs and Jev scores. $\Delta_m$ is 0.05 minus zero in pp,
with pointwise 95\% question-cluster intervals. Vote-3 uses three samples and
is re-voted consistently under tolerant grading.}
\label{tab:primary-margin}
\begin{tabularx}{\linewidth}{@{}Xrrrrr@{}}
\toprule
Task / model, contract & Greedy & Vote-3 & $m=0$ & $m=0.05$ & $\Delta_m$ (pp) [95\% CI]\\
\midrule
ARC / 1B, Strict & 66.23 & 70.72 & 71.22 & 71.25 & +0.03 [-0.41, +0.44]\\
ARC / 1B, Tolerant & 70.91 & 71.84 & 75.99 & 75.90 & -0.09 [-0.22, +0.00]\\
ARC / 3B, Strict & 83.91 & 84.85 & 86.81 & 86.81 & +0.00 [+0.00, +0.00]\\
ARC / 3B, Tolerant & 83.91 & 84.85 & 86.81 & 86.81 & +0.00 [+0.00, +0.00]\\
CSQA / 1B, Strict & 48.89 & 62.90 & 53.43 & 52.99 & -0.44 [-1.17, +0.27]\\
CSQA / 1B, Tolerant & 68.96 & 68.47 & 71.58 & 71.39 & -0.19 [-0.44, +0.03]\\
CSQA / 3B, Strict & 73.05 & 73.55 & 74.97 & 75.10 & +0.14 [-0.08, +0.38]\\
CSQA / 3B, Tolerant & 73.05 & 73.55 & 74.97 & 75.10 & +0.14 [-0.08, +0.38]\\
\bottomrule
\end{tabularx}

\end{table}

The \extendedresults{candidate and acceptance diagnostics} retain the complete
seven-margin grid and four candidate states. A positive margin
trades missed corrections against harms; no threshold is fitted in these
post-hoc replays. Strict CSQA1B forgoes \PrimaryCsqaLostFixes{} fixes and avoids
\PrimaryCsqaAvoidedHarm{} harms at 0.05 versus zero. Score-gap AUC conditions
on exactly one correct candidate, excludes exact-text skips, and gives half
credit to ties. Regrading changes state membership rather than Jev scores;
its curves are not calibrated risk estimates.

\subsection{Presentation and answer readout}\label{app:controls}\label{app:answer-validity}
The focused study has 500 ReClor contexts and 619 LogiQA context groups;
four rotations remain grouped. Direct Jev choices are reused across readouts,
and the repeated-sampling control uses three draws at seeds 4901--4903. Gains persist across positions,
but consistency is only 24.27--40.80\%, not an invariance guarantee.

\begin{table}[htbp]
\centering\small
\caption{Focused-control accuracy (\%), averaged over four option rotations.
Free parses the draft; structured adds a constrained choice. Fixes and damage
pool 2,000 ReClor or 2,604 LogiQA decisions per readout. Readouts share drafts
and direct decisions. Direct Jev selects a supplied option without generating text.}
\label{tab:focused}
\begin{tabularx}{\linewidth}{@{}Xrrrrrr@{}}
\toprule
Task, readout & Greedy & SAR--Jev & Abs. $\Delta$ (pp) & Direct Jev & Fixes & Damage\\
\midrule
ReClor, free & 46.35 & 52.40 & +6.05 & 95.90 & 126 & 5\\
ReClor, structured & 51.20 & 57.10 & +5.90 & 95.90 & 120 & 2\\
LogiQA, free & 31.18 & 35.60 & +4.42 & 71.35 & 142 & 27\\
LogiQA, structured & 34.22 & 38.48 & +4.26 & 71.35 & 139 & 28\\
\bottomrule
\end{tabularx}

\end{table}
\begin{table}[htbp]
\centering\small
\setlength{\tabcolsep}{4pt}
\caption{Post-hoc attribution comparing paired reversed-order and same-order repeat
judgments on fixed candidates. Swaps counts changed response identities; Grades
counts changed correctness. Fix $+/-$: gained/lost corrections; Harm $+/-$:
introduced/removed harms, all relative to greedy. Granite uses prespecified strict
grades and 200 questions with three draws per row; Phi/Qwen use the post-hoc
exact-option readout and 50 questions with one draw per row. Called excludes
exact-text skips. These are overlapping model/task cohorts, not independent
replications to pool.}
\label{tab:order-attribution}
\begin{tabularx}{\linewidth}{@{}Xrrrrrr@{}}
\toprule
Generator / task & Pairs & Called & Swaps & Grades & Fix $+/-$ & Harm $+/-$\\
\midrule
Granite 1B / ARC & 600 & 598 & 61 & 8 & 3/2 & 1/2\\
Granite 3B / ARC & 600 & 588 & 56 & 0 & 0/0 & 0/0\\
Granite 1B / CSQA & 600 & 589 & 103 & 28 & 11/8 & 4/5\\
Granite 3B / CSQA & 600 & 576 & 62 & 1 & 0/0 & 0/1\\
Phi / ARC & 50 & 50 & 14 & 0 & 0/0 & 0/0\\
Phi / CSQA & 50 & 50 & 7 & 1 & 1/0 & 0/0\\
Qwen / ARC & 50 & 50 & 6 & 0 & 0/0 & 0/0\\
Qwen / CSQA & 50 & 50 & 7 & 1 & 0/0 & 1/0\\
\bottomrule
\end{tabularx}

\end{table}

The post-hoc tolerant parser retains strict acceptances or permits one terminal
inline \texttt{Final answer: X} with optional period/whitespace. Missing,
ambiguous or nonterminal markers fail. It was fixed before rescoring all
4,786 records. On CSQA1B it restores \ParserCsqaGreedyRecovered{} greedy and
\ParserCsqaSelectedRecovered{} selected grades across 3,663 pairs, explaining
the 61-grade difference in gains. A common mask of two strict-parseable
candidates still retains a positive gain, conditional on that subset.

\begin{table}[htbp]
\centering\small
\caption{Post-hoc format-tolerant accuracy (\%) on the primary sets.
SAR--Jev outputs remain fixed. Fixed Vote-3 regrades the original output;
Re-voted parses all three saved samples tolerantly before applying the original
vote, earliest-tie and fallback rules. No new generations or judgments are used.}
\label{tab:format}
\begin{tabularx}{\linewidth}{@{}Xrrrrr@{}}
\toprule
Task / model & Greedy & SAR--Jev & Abs. $\Delta$ (pp) [95\% CI] & Fixed Vote-3 & Re-voted\\
\midrule
ARC / 1B & 70.91 & 75.90 & +4.99 [4.02, 6.02] & 72.03 & 71.84\\
ARC / 3B & 83.91 & 86.81 & +2.90 [2.15, 3.71] & 84.85 & 84.85\\
CSQA / 1B & 68.96 & 71.39 & +2.43 [1.67, 3.22] & 68.22 & 68.47\\
CSQA / 3B & 73.05 & 75.10 & +2.05 [1.28, 2.81] & 73.55 & 73.55\\
\bottomrule
\end{tabularx}

\end{table}
\begin{table}[htbp]
\centering\small
\setlength{\tabcolsep}{3pt}
\caption{Common strict-valid candidate pairs. Questions counts those with at least
one eligible pair; Pairs counts eligible decisions. Accuracy and post-hoc
pointwise 95\% gain intervals condition on this shared subset, not explanation
quality.}
\label{tab:common-valid}
\begin{tabularx}{\linewidth}{@{}Xrrrrr@{}}
\toprule
Task / model & Questions & Pairs & Greedy & SAR--Jev & Gain (pp) [95\% CI]\\
\midrule
ARC / 1B & 984 & 2,749 & 71.52 & 76.50 & 4.98 [3.94, 6.05]\\
ARC / 3B & 1,042 & 3,078 & 86.52 & 88.82 & 2.31 [1.65, 3.05]\\
CSQA / 1B & 857 & 2,084 & 67.03 & 69.77 & 2.74 [1.85, 3.67]\\
CSQA / 3B & 1,190 & 3,513 & 75.29 & 77.03 & 1.74 [1.00, 2.48]\\
\bottomrule
\end{tabularx}

\end{table}

Consistent tolerant voting parses all three samples before aggregation. Of
4,786 records, 909 acquire newly parsed samples. On primary CSQA1B, 261/1,221
winners change: 20 are corrected and 17 harmed, moving 68.22\% to 68.47\%.
ARC1B moves 72.03\% to 71.84\%; 3B scores stay fixed. Jev-minus-revoted
intervals use 10,000 question resamples (20261102), retaining three Jev draws.
These descriptive readouts do not redefine the primary endpoints or test families.

\subsection{Instruction and explanation grading}\label{app:ifeval-grading}\label{app:answer-quality}
IFEval prompt compliance requires every instruction to pass; instruction
compliance pools grades and their average is arithmetic. Its 541 prompts,
834 instructions per draw and three draws remain grouped in 10,000 resamples
(191032). A separate grader check fixes nondeterministic language detection
at seed 5100, with 0/2800 sensitivities and Python seed 5100. The primary
setting reproduces every recorded grade; all sensitivity settings retain gains.
The improvement appears both when every instruction must pass and when
instructions are scored individually. Their arithmetic average is not a third
independent evaluation.

\begin{table}[htbp]
\centering\small
\caption{IFEval strict metrics (\%) from recorded grades: 541 prompts, 834 instructions
per draw and three draws. Post-hoc 95\% intervals use 10,000 prompt-cluster
resamples (seed 191032), keeping all instructions/draws together. The primary
interval uses the same recorded grades.}
\label{tab:ifeval-metrics}
\begin{tabularx}{\linewidth}{@{}Xrrr@{}}
\toprule
Strict metric & Greedy & SAR--Jev & Abs. $\Delta$ (pp) [95\% CI]\\
\midrule
Prompt & 75.60 & 78.87 & +3.27 [1.91, 4.74]\\
Instruction & 82.49 & 84.53 & +2.04 [1.08, 3.08]\\
Average & 79.05 & 81.70 & +2.65 [1.52, 3.90]\\
\bottomrule
\end{tabularx}

\end{table}

The masked explanation audit selects two pairs per task/backbone/outcome
stratum where available, yielding 29 pairs and 58 assessments. The automated reviewer
sees anonymous responses without scores, identities or reference grades;
judgments are sealed before unmasking. Prior aggregate context and deliberate
outcome sampling preclude independent human validation or population estimates.
Seven choices improve, one worsens and one uncertain choice becomes correct.
Selected explanations retain five contradicted and six uncertain judgments;
four compliant answers become noncompliant.

\begin{table}[htbp]
\centering\small
\caption{Stratified 29-pair automated audit. Each dimension totals 29 per arm;
selected outputs reuse a reviewed candidate. No explanation is absent.
Uncertainty and deliberate outcome sampling preclude population estimates.}
\label{tab:semantic}
\begin{tabularx}{\linewidth}{@{}Xrrr@{}}
\toprule
Automated judgment & Greedy & Sample & SAR--Jev\\
\midrule
Answer: correct & 15 & 23 & 22\\
Answer: incorrect & 9 & 2 & 3\\
Answer: uncertain & 5 & 4 & 4\\
Explanation: supported & 15 & 17 & 18\\
Explanation: contradicted & 4 & 6 & 5\\
Explanation: uncertain & 10 & 6 & 6\\
Format: compliant & 24 & 23 & 19\\
Format: noncompliant & 3 & 4 & 7\\
Format: uncertain & 2 & 2 & 3\\
\bottomrule
\end{tabularx}

\end{table}

\subsection{Source-grounded generation}\label{app:facts}
All \FactsCount{} FACTS requests~\cite{factsgrounding} use complete sources, unchanged Granite 1B,
one greedy/sample pair and Jev 1.13 at 0.05. The \FactsAnswers{} unique masked
packets receive one model assessment: 44 in one shared-context conversation and 1,624
across three \texttt{gpt-6-astra}/\texttt{xhigh} sessions, without an immutable
provider revision. Same-source answers are digest-ordered and identical
responses share grades. Success requires source support for every substantive
claim and request fulfillment, including format. Eight empty outputs fail
eligibility and remain unsuccessful in the comparison. Three grounding
judgments are unresolved, but those responses also fail eligibility, so every
combined outcome is determined.

\begin{table}[htbp]
\centering\small
\caption{Exploratory model-scored FACTS on \FactsCount{} cases (\%). Success requires
source support and request fulfillment; this is not the official multi-judge FACTS score.}
\label{tab:facts}
\begin{tabularx}{\linewidth}{@{}Xrr@{}}
\toprule
Method & Successes & Score (\%)\\
\midrule
Greedy Granite & 260 & 30.37\\
Ordinary sample & 268 & 31.31\\
SAR--Jev & 315 & 36.80\\
\bottomrule
\end{tabularx}

\end{table}

Selection corrects \FactsFixes{} and harms \FactsDamage{} answers. Its gain is
\FactsGain{} pp [\FactsLower{}, \FactsUpper{}] over greedy and
\FactsSampleGain{} pp [\FactsSampleLower{}, \FactsSampleUpper{}] over the
sample. Intervals use 100,000 source-document resamples (191101), conditional
on frozen grades and excluding grading error. Crucially, evaluator validation
fails the 90\% agreement requirement: Qwen/Codex score 78.1\%/87.5\% on 32
model-reviewed references. On \FactualValidationCount{} human-labeled RAGTruth~\cite{ragtruth}
sources, Codex agrees on \FactualValidationHits/\FactualValidationCount{}
(\FactualValidationAgreement\%; Wilson 95\% interval
\FactualValidationLower--\FactualValidationUpper\%), counting the unresolved
case in the denominator. The counts describe success under this fixed evaluator;
they do not establish an independently validated reduction in factual errors
or the official multi-judge FACTS score.

\section{Compute and deployment}\label{app:compute}
Generation components exclude loading, idle time, grading, archiving,
failures and verification unless specified. Logical policy attribution can
reuse the same physical work and must not be summed. PyTorch memory peaks
exclude driver/host memory; nominal capacity is not a minimum serving
requirement. Hosted compute is unobserved. Allocation estimates, provider
allowances and measured request latency are different quantities.

\begin{table}[htbp]
\centering\small
\caption{Primary verifier calls and answer replacements. Denominators include
all question--draw decisions and text-agreement skips; three draws share each
greedy answer. Called counts completed non-skipped judgments, not attempts.
Replaced counts accepted samples, including unchanged correctness.}
\label{tab:activity}
\begin{tabularx}{\linewidth}{@{}Xrrrrr@{}}
\toprule
Task / model & Decisions & Called & Call (\%) & Replaced & Replace (\%)\\
\midrule
ARC / 1B & 3,207 & 3,187 & 99.38 & 471 & 14.69\\
ARC / 3B & 3,207 & 3,122 & 97.35 & 370 & 11.54\\
CSQA / 1B & 3,663 & 3,583 & 97.82 & 617 & 16.84\\
CSQA / 3B & 3,663 & 3,511 & 95.85 & 445 & 12.15\\
Total & 13,740 & 13,403 & 97.55 & 1,903 & 13.85\\
\bottomrule
\end{tabularx}

\end{table}

\paragraph{Hardware and cached work.}\label{app:confirmation-compute}\label{app:family-compute}\label{app:math-compute}\label{app:pair-work}\label{app:open-pair-work}
The Granite choice evaluation uses four Azure T4 workers (16 GB GPU, eight vCPUs,
56 GiB host RAM) with serial FP32 replicas. Qwen/Phi and BF16 mathematics use
two AWS L4 workers (24 GB GPU, four vCPUs, 16 GiB host RAM) and a two-vCPU/2 GiB
CPU coordinator. Their runtime pins Python 3.12.13, PyTorch 2.8.0+cu128 and
Transformers 5.22.1. The Open construction control uses two AWS A10G workers
(24 GB, four vCPUs, 16 GiB host RAM), FP32, PyTorch 2.8.0 and Transformers 4.57.1;
its longest complete input is 3,498 tokens.

The \extendedresults{study resource tables} retain all generation counts,
tokens, measured times and peaks, including development and excluded admission
work. The candidate-construction comparison makes no generator calls: \PairPhysical{}
Jev successes and \PairSkips{} exact-text skips have no failed/unknown usage.
Open records \OpenPairForwards{} target forwards, two per called pair, and
\OpenPairSkips{} skips without failed/unknown forwards; its excluded pilot and
mechanical probes are reported separately. The broad-task resource ledgers retain
\SamplingUnknownGeneration{} interrupted generations and \SamplingUnknownJev{}
ambiguous Jev attempts; complete allocation costs are unavailable.

\begin{table}[htbp]
\centering\small
\caption{Nominal device capacity and shared-worker admission memory. Worker counts
refer to Azure partitions; probe peaks are PyTorch allocations, not full-run
or isolated-policy memory.}
\label{tab:hardware}
\begin{tabularx}{\linewidth}{@{}Xrrrr@{}}
\toprule
GPU & Capacity (GB) & Workers & Probe (GiB) & Probe tokens\\
\midrule
A100 & 80 & 9 & 13.63 & 30,720\\
T4 & 16 & 15 & 7.10 & 4,096\\
L40S & 48 & -- & 13.63 & 30,720\\
\bottomrule
\end{tabularx}

\end{table}

\paragraph{Hosted decision comparison.}\label{app:decision-work}
This study reuses every generator response and needs no new GPU inference.
One AWS \texttt{t3.small} supplies two vCPUs and 2 GiB RAM; Python 3.13.14 and
NumPy 2.5.3 run collection/analysis. Development, evaluation and registered
diagnostics yield 51,720 accepted judgments, 1,194 exact-text skips and three
additional unknown-usage attempts. Four separate authored probes test interfaces.

\begin{table}[htbp]
\centering\small
\setlength{\tabcolsep}{4pt}
\caption{Hosted decision-verifier work, including development and diagnostic
requests. Physical admissions include attempts with uncertain provider usage;
accepted judgments are counted separately. Token and timing components exclude
reused generation. Conservative monetary accounting includes unknown-attempt
reserves and is not a provider invoice or total system cost.}
\label{tab:decision-transfer-work}
\begin{tabularx}{\linewidth}{Xrrrrrrr}
\toprule
Verifier & Admitted & Accepted & In. M & Out. M & Median POST s & Known est. \$ & Reserve \$ \\
\midrule
Jev & 17,240 & 17,240 & 16.175 & 0.690 & 0.171 & 0.817 & 0.000 \\
Clef & 17,241 & 17,240 & 13.623 & 0.000 & 0.316 & 5.002 & 0.016 \\
Luna & 17,242 & 17,240 & 15.373 & 0.000 & 0.164 & 3.850 & 0.033 \\
\bottomrule
\end{tabularx}

\end{table}

The conservative ledger total is USD 9.72, including USD 0.049 unknown-usage
reserves. Input-token allowances are USD 0.05/0.24/0.25 per million for
Jev/Clef/Luna, plus USD 0.0001 per Clef request and upward micro-dollar rounding.
These are accounting allowances, not invoices; CPU, storage, network, tax and
authored probes are separate. Recorded POST durations, status polling and
admission-to-acceptance time exclude reused generation and hidden computation.
The numerical audits check usage counters; privately hashed journals support the
separately recorded latency replay.

\subsection{Isolated request measurements}\label{app:practical}
The deployment study hash-selects 50 ARC and 50 CSQA questions from exposed
primary cases. Five policies independently regenerate 100 requests in three
rounds on both backbones: 3,000 requests, not independent accuracy cases.
Each fresh process uses one A100 80 GB with only required models resident.
Warm serial timing excludes loading/warm-up but includes tokenization,
generation, selection, synchronization, hosted retries and evidence writes;
initial-intent/final-completion writes lie outside it. Serial occupancy includes
API/archive waits and is not GPU-active time, billed allocation or throughput.

Direct contrasts resample 50 questions within each task 10,000 times (202611043),
retaining all rounds, policies and backbones and recomputing medians before ratios.
The \extendedresults{deployment uncertainty tables} retain task-specific
intervals (191031) and all 16 contrasts. Jev median-latency ratios versus
greedy are 3.06--3.41, all intervals above one; accuracy intervals include zero
in three of four contrasts. The 1B improvements/regressions are
\DeployOneImprovements{}/\DeployOneRegressions{}; 3B gives
\DeployThreeImprovements{}/\DeployThreeRegressions{}. These separately generated
policy transitions are not internal-pair fixes/harms. Open uses 21.42/29.74 GiB
allocated memory for 1B/3B. Identical saved grades do not establish equivalence.

\begin{table}[H]
\centering\small
\caption{Warm serial deployment: 100 shared questions, three rounds per
policy/backbone. Outputs excludes verifier work; accuracy averages 300 outcomes;
p50/p95 are full-request seconds. Peak is observed PyTorch allocated memory,
including both resident models for Open, not total device usage or capacity.}
\label{tab:deployment}
\begin{tabularx}{\linewidth}{@{}Xrrrrr@{}}
\toprule
Model / policy & Outputs & Accuracy (\%) & p50 (s) & p95 (s) & Peak (GiB)\\
\midrule
1B / Greedy & 1 & 51.00 & 2.91 & 4.64 & 6.14\\
1B / Sample & 1 & 52.33 & 2.96 & 4.71 & 6.14\\
1B / Vote-3 & 3 & 67.00 & 8.80 & 12.65 & 6.14\\
1B / SAR--Jev & 2 & 55.00 & 9.30 & 11.90 & 6.14\\
1B / Open verifier & 2 & 52.00 & 7.37 & 10.35 & 21.42\\
3B / Greedy & 1 & 73.00 & 3.36 & 6.30 & 13.84\\
3B / Sample & 1 & 74.00 & 3.64 & 7.56 & 13.84\\
3B / Vote-3 & 3 & 74.00 & 10.87 & 25.33 & 13.84\\
3B / SAR--Jev & 2 & 75.00 & 10.37 & 16.77 & 13.84\\
3B / Open verifier & 2 & 73.33 & 8.77 & 16.58 & 29.74\\
\bottomrule
\end{tabularx}

\end{table}
\begin{table}[H]
\centering\small
\caption{Work per request and normalized serial occupancy. Output tokens and generator
positions count every candidate and repeated prompt processing. Open-verifier
work is additional to generator positions but included in time. Normalization
adds no observations.}
\label{tab:deployment-work}
\begin{tabularx}{\linewidth}{@{}lrrr@{}}
\toprule
Model / policy & Output tokens/request & Processed positions/request & Serial hours/1,000\\
\midrule
1B / Greedy & 54.38 & 159.72 & 0.86\\
1B / Sample & 54.40 & 159.74 & 0.88\\
1B / Vote-3 & 163.20 & 479.22 & 2.56\\
1B / SAR--Jev & 108.78 & 319.46 & 2.67\\
1B / Open verifier & 108.78 & 319.46 & 2.15\\
3B / Greedy & 73.70 & 167.81 & 1.07\\
3B / Sample & 77.71 & 171.82 & 1.18\\
3B / Vote-3 & 233.13 & 515.46 & 3.38\\
3B / SAR--Jev & 151.41 & 339.63 & 3.12\\
3B / Open verifier & 151.41 & 339.63 & 2.72\\
\bottomrule
\end{tabularx}

\end{table}
\begin{table}[H]
\centering\small
\setlength{\tabcolsep}{4pt}
\caption{Direct deployment contrasts on 100 shared questions.
Positive accuracy $A-B$ favors $A$; latency ratio $A/B>1$ means $A$ is slower.
Brackets are post-hoc pointwise 95\% task-stratified question-bootstrap intervals,
retaining three rounds. Policies independently generate responses on this exposed cohort.}
\label{tab:deployment-policies}
\begin{tabularx}{\linewidth}{@{}Xrr@{}}
\toprule
Comparison $A-B$ & Accuracy $\Delta$ (pp) [95\% CI] & p50 ratio $A/B$ [95\% CI]\\
\midrule
1B Jev $-$ 1B Vote-3 & -12.00 [-19.00, -5.00] & 1.056 [1.019, 1.089]\\
3B Jev $-$ 3B Vote-3 & +1.00 [-1.67, +4.00] & 0.955 [0.927, 0.992]\\
3B greedy $-$ 1B Jev & +18.00 [+9.33, +27.00] & 0.361 [0.338, 0.376]\\
\bottomrule
\end{tabularx}

\end{table}

\end{document}